\documentclass[10pt,twocolumn,letterpaper]{article}
\extrafloats{100}

\usepackage[pagenumbers]{cvpr}

\ifdefined\pdfsuppressptexinfo\pdfsuppressptexinfo=-1\fi
\usepackage[T1,OT1]{fontenc}
\DeclareTextCommand{\k}{OT1}[1]{{\fontencoding{T1}\selectfont\k{#1}}}

\usepackage{cuted} 

\usepackage{currfile} 

\usepackage{caption}

\usepackage{graphicx}
\usepackage{amsmath}
\usepackage{amssymb}
\usepackage{booktabs}
\usepackage{microtype}
\usepackage{float}
\usepackage{enumitem}
\usepackage{multirow}
\usepackage{xspace}
\usepackage{xcolor}
\usepackage{pifont}
\usepackage{tabularx}
\usepackage[normalem]{ulem}

\newcommand{\ul}[1]{\uline{#1}}

\newcommand{\nbf}[1]{{\noindent \textbf{#1.}}}

\newcommand{\TODO}[1]{\textbf{\color{red}[TODO: #1]}}
\renewcommand{\TODO}[1]{}

\usepackage{colortbl}
\usepackage{threeparttable}
\usepackage{makecell}
\usepackage{placeins}
\definecolor{ocbHighlight}{HTML}{E9F4FC}
\definecolor{ocbSig}{HTML}{C9DCEF}
\newcommand{\ocbshaderow}{\noalign{{\color{ocbHighlight}\hrule height \dimexpr\ht\strutbox+\dp\strutbox\relax}\vskip-\dimexpr\ht\strutbox+\dp\strutbox\relax}}

\definecolor{cvprblue}{rgb}{0.21,0.49,0.74}
\usepackage[pagebackref,breaklinks,colorlinks,allcolors=cvprblue]{hyperref}
\AtEndPreamble{\crefname{table}{Table}{Tables}\Crefname{figure}{Figure}{Figures}}
\makeatletter\patchcmd{\@maketitle}{\begin{tabular}[t]{c}}{\begin{tabular}[t]{@{}c@{}}}{}{\PackageWarningNoLine{arxiv}{author-block patch not applied}}\makeatother

\def\confName{CVPR}
\def\confYear{2027}

\title{Learning Cancer Treatment Decisions from Scans and Records with AlphaCura}

\author{
Wenxuan Li\textsuperscript{1,2,3,}\thanks{Equal contribution.} \quad
Hanxue Gu\textsuperscript{4,}\footnotemark[1] \quad
Assanali Aidarkhan\textsuperscript{5} \quad
Xinze Zhou\textsuperscript{1} \quad
Szymon P\l{}otka\textsuperscript{6} \\
Gorkem Durak\textsuperscript{7} \quad
Bekezhanova Aidana Armankyzy\textsuperscript{8} \quad
Amangeldina Fariza Zhandosovna\textsuperscript{8} \\
Jie Bao\textsuperscript{4} \quad
Arkadiusz Sitek\textsuperscript{2,3} \quad
Ulas Bagci\textsuperscript{7} \quad
Kang Wang\textsuperscript{4} \quad
Yang Yang\textsuperscript{4} \quad
Pedro R. A. S. Bassi\textsuperscript{1,2,3} \\
Jakipov Murat\textsuperscript{8} \quad
Prashant Kumar Jamwal\textsuperscript{5} \quad
Zangir Iklassov\textsuperscript{9} \quad
Zongwei Zhou\textsuperscript{1,10,}\thanks{Correspondence to Zongwei Zhou (\href{mailto:zzhou82@jh.edu}{\textsc{zzhou82@jh.edu}})} \\[2.5mm]
\textsuperscript{1}Johns Hopkins University \quad
\textsuperscript{2}Massachusetts General Hospital \quad
\textsuperscript{3}Harvard Medical School \\
\textsuperscript{4}University of California, San Francisco \quad
\textsuperscript{5}Nazarbayev University \\
\textsuperscript{6}Jagiellonian University \quad
\textsuperscript{7}Northwestern University \quad
\textsuperscript{8}National Research Oncology Center \\
\textsuperscript{9}Mohamed bin Zayed University of Artificial Intelligence \quad
\textsuperscript{10}Johns Hopkins Medicine 
}

\begin{document}
\maketitle

\begin{strip}
\vspace{-1.5cm}
\centering
\includegraphics[width=\textwidth]{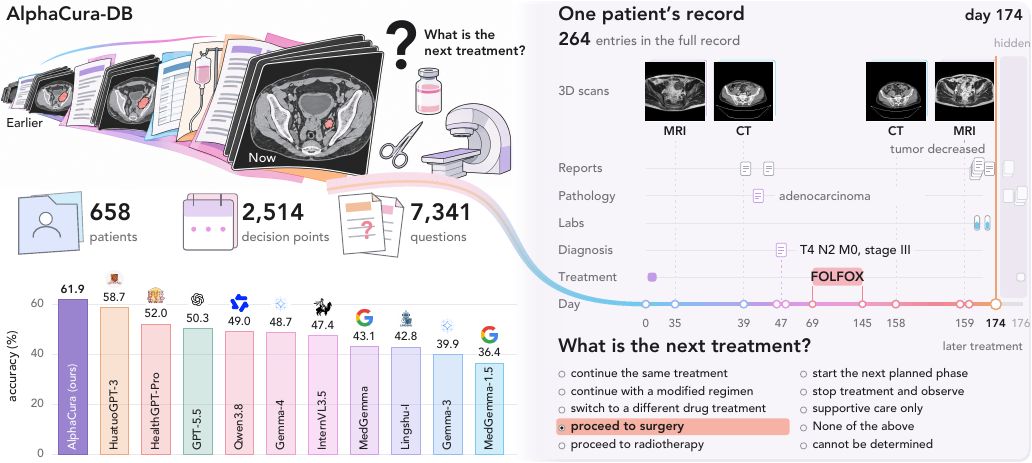}
\captionof{figure}{\textbf{AlphaCura-DB benchmarks clinical decision-making from longitudinal 3D scans and hospital records.} \textbf{Left:} AlphaCura-DB curates 7,341 multiple-choice questions at 2,514 dated decision points across 658 cancer patients; on the official test set, ten zero-shot vision-language models reach 36.4\%--58.7\% accuracy, whereas AlphaCura reaches up to 61.9\%. \textbf{Right:} At one decision point (day 174 of a 264-entry record), a model combines earlier 3D CT and MRI scans, reports, laboratory results, diagnosis, and prior treatment, with future entries and the scans' imaging reports hidden, to select the ground-truth option for the next treatment. Moving vision-language evaluation from single-image queries to leakage-free longitudinal records exposes why zero-shot models fail on clinical decisions and enables AlphaCura to learn them from hospital records. Additional results and detailed tables are provided in Supp.~\S{}D--\S{}E.}
\label{fig:overview}
\end{strip}

\begin{abstract}
Choosing how to treat a cancer patient requires combining 3D scans, pathology reports, and laboratory results over months of care. No public benchmark pairs these longitudinal hospital records with the treatment decisions clinicians actually made. We introduce AlphaCura-DB, which collects de-identified longitudinal records of 718 cancer patients across 26 primary sites (including 1,725 3D CT, MRI, and PET scans) and curates 7,341 multiple-choice questions at 2,514 leakage-free dated decision points through quote-verified extraction and multi-round clinician review. Built on AlphaCura-DB, we introduce AlphaCura, a set of vision-language models fine-tuned on these longitudinal records. Benchmarking ten zero-shot vision-language models, including GPT-5.5, alongside an independent clinician reader study reveals a sharp divide between identifying \emph{clinical findings} and making \emph{clinical decisions}: zero-shot models extract clinical findings from text records while barely using the images, yet every zero-shot model fails on clinical decisions, falling well below a patient-blind most-frequent-answer baseline. Lightweight AlphaCura establishes the state of the art, reaching up to 61.9\% overall accuracy and 59.6\% on clinical decisions (+17.7 points above the best zero-shot model and +31.9 points above GPT-5.5) while outperforming or tying all ten zero-shot models across 6 of 8 tasks. Longitudinal hospital records thus provide a strong supervision signal for clinical decisions that zero-shot pretraining misses, while exposing reading 3D scans and selecting next tests in the closed-loop setting as key open challenges for vision-language models. 
\end{abstract}

\section{Introduction}
\label{sec:intro}

Most vision-language benchmarks ask questions about one image~\citep{antol2015vqa,goyal2017making,yue2024mmmu} or several images and videos in one modality~\citep{fu2024blink,wang2025muirbench,fu2025videomme}, with an answer written in advance~\citep{agrawal2018dont,chen2024we}. Existing medical benchmarks follow the same pattern, querying a single image~\citep{lau2018dataset,he2020pathvqa}, a short text vignette~\citep{jin2021disease}, or 2D chest X-rays paired with hospital-record tables~\citep{bae2023ehrxqa}. Cancer care poses a different problem: clinicians combine 3D scans, imaging reports, pathology reports, and laboratory results across months of care, because each modality provides only partial, dated evidence~\citep{lipkova2022artificial,boehm2022harnessing}. Although hospitals record both this longitudinal evidence and the resulting decisions, no public benchmark pairs them. In this paper, we ask: \textit{can a vision-language model reach the clinical decisions made for a cancer patient from that patient's longitudinal scans, reports, and laboratory results?}

\begin{figure*}[t]
\centering
\includegraphics[width=\textwidth]{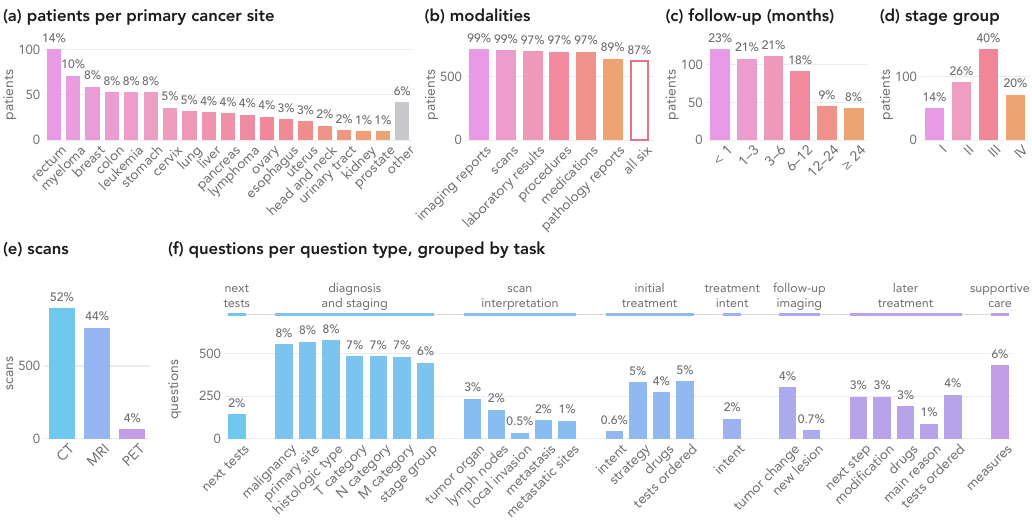}
\caption{\textbf{AlphaCura-DB spans 718 patients, 26 cancer sites, six modalities, and eight tasks.} The number above a bar is its share of the panel. (a) Primary site of the 705 patients with a tumor (13 evaluated patients have no malignancy); ``other'' groups named sites with fewer than 10 patients, tumor sites outside the 26 named sites, and unknown primaries. (b) Patients with each modality out of 718; the open bar counts the 622 (86.6\%) with all six. (c) Time from the first to the last decision point for the 517 patients whose decision points span more than one day (median 107 days). (d) Stage group at the first treatment decision for 358 patients. (e) The 1,725 scans: 896 CT, 762 MRI, and 67 PET. (f) The 7,341 verified questions per question type, grouped by the eight tasks (\cref{sec:tasks}). Additional statistics and detailed tables are provided in Supp.~\S{}B.}
\label{fig:dataset_stats}
\end{figure*}

To answer this question, we build \textbf{AlphaCura-DB} from de-identified longitudinal hospital records of 718 cancer patients across 26 primary sites, pairing 1,725 3D CT, MRI, and PET scans with imaging reports, pathology reports, laboratory results, and tumor-board treatment decisions (\cref{fig:dataset_stats}). Across 2,514 dated \emph{decision points} (moments of care at which clinicians recorded a finding or made a decision), AlphaCura-DB curates 7,341 verified multiple-choice questions across 658 patients, hiding future entries and the scans' imaging reports to prevent leakage (\cref{fig:overview,sec:construction}). These questions benchmark two major capabilities across eight tasks: identifying \ul{clinical findings} from prior evidence and making \ul{clinical decisions} for the next step of care (\cref{sec:benchmark}).

Evaluating ten vision-language models \emph{zero-shot} (nine open-weight models up to 31B parameters and GPT-5.5) alongside an independent board-certified clinician reader yields three main results (\cref{sec:experiments}). \emph{\textbf{First}, models capture clinical findings but fail on clinical decisions} (\cref{tab:main_summary,fig:reasoning_results}): every zero-shot model exceeds a patient-blind \emph{most-frequent-answer baseline} on clinical findings, yet every model falls below it on clinical decisions, mostly by selecting another option or adding extra options (\cref{fig:failures}). An independent clinician reading unfamiliar records without local tumor-board context shows the same drop, indicating that clinical decisions depend on center-specific practice. \emph{\textbf{Second}, zero-shot models rely on text records rather than images} (\cref{tab:shortcut,tab:ablation}): models depend on the patient record rather than question shortcuts, yet removing the images barely changes accuracy, standalone scan interpretation trails the baseline across all models, and replacing images with imaging reports improves clinical findings without improving clinical decisions. \emph{\textbf{Third}, missing next tests degrades downstream diagnosis} (\cref{fig:sequential}): zero-shot models rarely select the clinicians' next tests, so in a \emph{closed-loop} setting that retains only the results of model-chosen tests, diagnosis and staging accuracy drops across all ten models.

To test whether models can learn these decisions from hospital records, we introduce \textbf{AlphaCura}, a set of vision-language models fine-tuned on AlphaCura-DB with LoRA adapters~\citep{hu2022lora} without modifying the underlying models (\cref{sec:alphacura}). Instantiated on 4B and 8B open-weight models, AlphaCura surpasses all ten zero-shot models, including GPT-5.5 and 27B medical models, reaching up to 61.9\% overall accuracy and matching the baseline on clinical decisions (\cref{tab:finetuning}). Controlled ablations and an external transfer check show that language-model fine-tuning learns clinical decisions from text records, leaving reading 3D scans and selecting next tests in the closed-loop setting as open challenges (\cref{sec:alphacura,sec:experiments}). Alongside our curation pipeline with clinician review, zero-shot evaluation, and clinician reader study, our two main contributions are:

\begin{itemize}
    \item \textbf{AlphaCura-DB:} A public benchmark of 718 longitudinal cancer records and 7,341 verified questions at 2,514 dated decision points across eight clinical tasks (\cref{sec:dataset,sec:benchmark}).
    \item \textbf{AlphaCura:} A set of vision-language models fine-tuned on AlphaCura-DB that set the state of the art and close the zero-shot gap on clinical decisions (\cref{sec:alphacura}).
\end{itemize}

\section{Related Work}
\label{sec:related}

\nbf{Medical VQA and clinical agents}
Existing medical benchmarks largely query isolated text vignettes~\citep{jin2021disease,zuo2025medxpertqa}, single 2D images~\citep{lau2018dataset,he2020pathvqa,hu2024omnimedvqa}, or standalone 3D scans~\citep{bai2024m3d,hamamci2026generalist,chen2025vision,chen2026deeptumorvqa} with static answers written in advance. Recent clinical agent benchmarks introduce multi-turn test selection and multi-step care, but rely on simulated clinic interactions~\citep{li2024agenthospital,schmidgall2026agentclinic}, published case vignettes~\citep{nori2026sequential}, or text-centric and 2D-slice hospital records~\citep{hager2024evaluation,liu2025medchain}. None evaluates sequential cancer treatment decisions from a real patient's longitudinal 3D scans and hospital record.

\nbf{Clinical and imaging datasets}
Among public clinical datasets, MIMIC~\citep{johnson2023mimic,johnson2019mimic} is the most comprehensive resource to date, linking longitudinal hospital records, laboratory results, medications, and reports with 2D chest X-rays across over 180,000 hospital admissions. However, MIMIC focuses on acute emergency and intensive-care episodes and provides only 2D chest X-rays, whereas 3D imaging and cancer datasets omit laboratory results, full imaging reports, or treatment decisions~\citep{clark2013cancer,weinstein2013cancer,huang2023inspect,li2026cancerverse,bassi2025radgpt,blankemeier2026merlin,bassi2026merlin,li2025pants,chen2025scaling}. AlphaCura-DB extends public clinical data to longitudinal oncology care by pairing 3D CT, MRI, and PET scans (plus imaging reports spanning CT, MRI, PET, ultrasound, and endoscopy) with pathology reports, laboratory results, and dated treatment decisions.

\nbf{Oncology benchmarks}
Recent oncology benchmarks move toward multimodal patient evaluation, yet each omits essential elements of real tumor-board decision-making: text-only records or guideline-written reference plans without scans~\citep{hao2026lungcure,zhang2026patient}, 3D scans and clinical records without questions on treatment decisions~\citep{li2026gastricx,li2026radthinking}, or partial records where 3D scans are absent or reduced to 2D slices and presentation slides~\citep{vasilev2025mtbbench,munir2026oncotriad,li2026opentumorboard}. A medical world model plans treatment by simulating post-treatment CT, but for one cancer and one procedure~\citep{yang2025medical}. By contrast, AlphaCura-DB unites multi-date 3D scans (two or more scan dates for 409 patients), imaging and pathology reports, laboratory results, and real tumor-board treatment decisions of the same 718 newly released patients under both open-loop and closed-loop evaluation (detailed comparison table and extended survey in Supp.~\S{}A).

\section{AlphaCura-DB}
\label{sec:dataset}

\subsection{Collected Hospital Records}
\label{sec:source}
\label{sec:contents}

AlphaCura-DB is built from de-identified retrospective hospital records of 718 patients evaluated for cancer across 26 named primary sites (\cref{fig:dataset_stats}a) at a national cancer center (National Research Oncology Center). Institutional ethics approval with waived informed consent, identifier removal across text and DICOM volumes, per-patient random date-offset shifting that preserves exact inter-event intervals, and LLM-assisted Russian-to-English translation prior to quote verification and clinician review are detailed in Supp.~\S{}B.1.

Each patient has one time-ordered multimodal \emph{record} spanning six modalities of dated entries (\cref{fig:dataset_stats}b): 1,725 3D scans stored as DICOM volumes (\cref{fig:dataset_stats}e), 9,258 full-text imaging reports (CT, MRI, PET, ultrasound, and endoscopy), 3,172 pathology reports with tested biomarkers, 99,366 laboratory results (timestamp, value, unit, and reference range), 22,069 medication entries (drug, dose, and date), and 14,161 procedures (surgeries, radiotherapy sessions, and biopsies). Records also contain 922 dated treatment decisions (881 made by a tumor board), have a median of 149 entries, and span up to 17.5 years between first and last decision points (\cref{fig:dataset_stats}c,d; Supp.~\S{}B.1, \S{}B.3).

\subsection{Curating Decision Points and Questions}
\label{sec:construction}

A three-stage curation pipeline extracts structured annotations, verifies them programmatically and clinically, and builds questions deterministically. No language model runs after verification, so upstream updates regenerate AlphaCura-DB deterministically (full protocol in Supp.~\S{}B.2).

\nbf{Quote-verified extraction and clinician audit}
Claude Sonnet 5.5~\citep{anthropic2026sonnet55} and Claude Opus 5.5~\citep{anthropic2026opus55} independently annotated every de-identified record~\citep{agrawal2022large,bassi2025learning,bassi2026report,bassi2025scaling,chen2026benchx,li2026mri2rep} under a closed schema covering diagnosis and stage, dated treatment decisions, treatments, response assessments, complications with supportive measures, and CT, MRI, and PET imaging report findings. Every coded value must carry a verbatim quote from the record (over 30,000 quotes total), leaving unstated values empty without inference except standard TNM stage grouping from recorded categories. A deterministic program validates every verbatim quote, date, and coded value. Annotators reach 90.8\% agreement across 63,523 coded values; a language-model adjudicator~\citep{zheng2023judging,bassi2025label} resolves rule-governed disagreements, and unresolved values remain unused. Five board-certified clinicians (two medical oncologists and three radiologists) then audited all questions of the 5\% most disputed patients across four iterative rounds, updating annotations, protocol rules, and builder logic until incorrect ground truth on those hardest records fell below 8\% (Supp.~\S{}B.2). Selecting patients by annotator disagreement follows active learning~\citep{zhou2017fine,zhou2021active} and AI-assisted CT annotation~\citep{qu2023annotating,li2024abdomenatlas,li2025scalemai}.

\nbf{Leakage-free decision points and closed answer lists}
From the verified records, the deterministic builder creates 2,514 dated decision points (\cref{sec:intro}) and 7,341 verified questions across 658 patients and eight tasks (\cref{fig:dataset_stats}f, \cref{sec:tasks}). Each decision-point \emph{input} retains only record entries dated on or before that day and hides same-day entries that record or reveal the target finding or decision, preventing temporal leakage. Across 26 question types (19 single-choice and 7 multi-select), uniform prompts pair with 18 patient-invariant option lists (2--106 options, such as 29 primary sites and 106 anticancer drugs), eliminating case-specific distractor shortcuts. Every list ends with ``None of the above'' (ground truth on 1,677 questions where no listed option applies) and ``Cannot be determined from the information given'' (398 questions where prior evidence is insufficient).

\nbf{3D scans, 2D images, and image-report pairs}
Whereas a \emph{scan} is a 3D CT, MRI, or PET examination in the record, \emph{images} denote the 2D slices sampled from a scan and passed to a vision-language model. Decision-point inputs include the images of every scan acquired on or before that date (1,073 decision points have images). In addition, 468 scans form an \emph{image-report pair} with a same-modality imaging report dated within three days, supporting standalone scan interpretation (\cref{sec:tasks}) and three paired input versions (\cref{sec:runs}): with images, with imaging reports in their place, and with neither (Supp.~\S{}C.2).

\section{AlphaCura-DB Tasks and Evaluation}
\label{sec:benchmark}

\subsection{Verified Questions and Clinical Tasks}
\label{sec:tasks}

The 7,341 verified questions of AlphaCura-DB form eight tasks across cancer care (\cref{fig:dataset_stats}f, \cref{tab:main_summary}); each \emph{question type} queries one specific clinical attribute within a task, such as the primary site or the drugs of a treatment decision (decision points, questions, and option lists in Supp.~\S{}C.1). Three tasks evaluate \emph{clinical findings} (4,624 questions) read from prior clinical evidence, and five evaluate \emph{clinical decisions} (2,717 questions) choosing diagnostic tests, treatments, or supportive care.

\nbf{Clinical findings}
\emph{Diagnosis and staging} asks whether the patient has cancer, and for the primary site, histologic type, T, N, and M categories, and stage group. \emph{Scan interpretation} provides only the images of a single scan without the rest of the record and asks for the tumor site, regional lymph nodes, invasion of a neighboring organ, and metastases. \emph{\mbox{Follow-up} imaging} compares a follow-up scan with an earlier scan and asks how the tumor changed.

\nbf{Clinical decisions}
\emph{Next tests} asks which diagnostic tests clinicians ordered next, such as a chest CT or bone marrow biopsy. \emph{Initial treatment} asks for the first treatment decision: strategy (such as surgery first or neoadjuvant chemotherapy), intent, drugs, and ordered tests. \emph{Treatment intent} asks whether a treatment is curative, palliative, or supportive. \emph{Later treatment} asks whether each subsequent decision continues, modifies, switches, or starts the next planned phase, along with the modification, reason, drugs, and ordered tests. \emph{Supportive care} asks for supportive measures prescribed for a complication, such as growth factors, antiemetics, or antibiotics.

\subsection{Evaluation Settings and Modality Ablations}
\label{sec:runs}

\begin{table*}[t]
\centering
\caption{\textbf{AlphaCura-8B leads this table at 61.9\% overall accuracy, while zero-shot models reach 36.4\%--58.7\%.} We report accuracy (\%) and 95\% CIs by task and overall on the official test set (1,468 questions from 134 patients). AlphaCura-4B and AlphaCura-8B are MedGemma-1.5-4B and InternVL3.5-8B-Flash fine-tuned on AlphaCura-DB; each is shaded and listed last in the group of its base model. Zero-shot models exceed the most-frequent-answer baseline only on diagnosis and staging (up to 78.0\%) and follow-up imaging (up to 91.4\%), whereas AlphaCura reaches 100.0\% on treatment intent and 80.2\% on supportive care. Bold marks the highest accuracy in each column. Additional metrics are reported in Supp.~\S{}D--\S{}E.}
\label{tab:main_summary}
\label{tab:finetuning}
\scriptsize
\setlength{\tabcolsep}{3pt}
\begin{threeparttable}
\begin{tabular*}{\textwidth}{@{\hspace{\tabcolsep}\extracolsep{\fill}}lccccccccc}
\toprule
 & \multicolumn{3}{c}{clinical findings} & \multicolumn{5}{c}{clinical decisions} & \\
\cmidrule(lr){2-4}\cmidrule(lr){5-9}
model & \makecell[b]{diagnosis\\and staging} & \makecell[b]{scan\\interpretation} & \makecell[b]{follow-up\\imaging} & \makecell[b]{next\\tests} & \makecell[b]{initial\\treatment} & \makecell[b]{treatment\\intent} & \makecell[b]{later\\treatment} & \makecell[b]{supportive\\care} & overall \\
\midrule
most frequent answer & 39.4{\tiny\,(36.0, 42.6)} & \textbf{49.2}{\tiny\,(39.9, 58.7)} & 28.6{\tiny\,(20.3, 38.3)} & \textbf{17.2}{\tiny\,(4.5, 31.0)} & \textbf{54.0}{\tiny\,(47.1, 61.1)} & 95.7{\tiny\,(85.7, 100.0)} & \textbf{64.6}{\tiny\,(59.7, 69.9)} & 59.3{\tiny\,(47.4, 69.1)} & 46.9{\tiny\,(44.6, 49.0)} \\
clinician$^\ddagger$ & 41.7{\tiny\,(31.1, 55.6)} & 33.3{\tiny\,(0.0, 50.0)} & 83.3{\tiny\,(38.2, 100.0)} & 0.0{\tiny\,(0.0, 0.0)} & 20.0{\tiny\,(0.0, 90.6)} & 25.0{\tiny\,(0.0, 50.0)} & 22.7{\tiny\,(9.1, 30.0)} & 0.0{\tiny\,(0.0, 0.0)} & 31.0{\tiny\,(25.9, 39.6)} \\
\midrule
\multicolumn{10}{@{}l}{\textit{general-purpose closed-source models}} \\
\quad GPT-5.5{\tiny\citep{openai2026gpt55}} & 68.4{\tiny\,(63.6, 73.3)} & 23.5{\tiny\,(14.8, 32.8)} & 90.0{\tiny\,(83.3, 96.4)} & 6.9{\tiny\,(0.0, 18.5)} & 25.3{\tiny\,(18.3, 32.5)} & 95.7{\tiny\,(85.7, 100.0)} & 29.6{\tiny\,(19.2, 42.4)} & 17.4{\tiny\,(9.9, 26.2)} & 50.3{\tiny\,(47.3, 53.6)} \\
\addlinespace
\multicolumn{10}{@{}l}{\textit{general-purpose open-weight models}} \\
\quad Qwen3.8-27B{\tiny\citep{qwen2026qwen38checkpoint}} & 67.4{\tiny\,(62.6, 72.3)} & 38.6{\tiny\,(28.7, 48.1)} & 60.0{\tiny\,(48.0, 71.2)} & 0.0{\tiny\,(0.0, 0.0)} & 37.4{\tiny\,(29.4, 45.3)} & 95.7{\tiny\,(85.7, 100.0)} & 18.0{\tiny\,(9.0, 29.9)} & 7.0{\tiny\,(2.3, 12.7)} & 49.0{\tiny\,(45.3, 52.9)} \\
\quad Gemma-4-31B{\tiny\citep{gemmateam2026gemma4}} & 69.3{\tiny\,(64.3, 74.5)} & 18.9{\tiny\,(11.6, 26.2)} & 87.1{\tiny\,(78.7, 94.1)} & 3.4{\tiny\,(0.0, 12.0)} & 14.6{\tiny\,(8.2, 21.6)} & 95.7{\tiny\,(85.7, 100.0)} & 30.6{\tiny\,(21.6, 40.5)} & 14.0{\tiny\,(7.1, 22.1)} & 48.7{\tiny\,(45.5, 52.1)} \\
\quad InternVL3.5-8B-Flash{\tiny\citep{wang2025internvl35}} & 58.0{\tiny\,(54.3, 61.8)} & 28.0{\tiny\,(18.5, 37.9)} & 78.6{\tiny\,(64.7, 88.6)} & 0.0{\tiny\,(0.0, 0.0)} & 32.3{\tiny\,(26.2, 38.5)} & 91.3{\tiny\,(78.6, 100.0)} & 46.6{\tiny\,(39.5, 55.3)} & 3.5{\tiny\,(0.0, 7.8)} & 47.4{\tiny\,(44.9, 50.1)} \\
\quad Gemma-3-27B{\tiny\citep{gemmateam2025gemma3}} & 57.3{\tiny\,(53.2, 61.5)} & 12.1{\tiny\,(6.1, 19.1)} & 88.6{\tiny\,(80.9, 94.7)} & 0.0{\tiny\,(0.0, 0.0)} & 16.2{\tiny\,(10.4, 22.6)} & 87.0{\tiny\,(71.4, 100.0)} & 16.0{\tiny\,(11.2, 21.5)} & 8.1{\tiny\,(2.8, 14.3)} & 39.9{\tiny\,(36.9, 42.9)} \\
\rowcolor{ocbHighlight}\quad AlphaCura-8B & 64.6{\tiny\,(60.7, 68.6)} & 43.9{\tiny\,(35.5, 51.6)} & 85.7{\tiny\,(74.6, 94.0)} & 6.9{\tiny\,(0.0, 18.2)} & 49.0{\tiny\,(43.2, 54.9)} & \textbf{100.0}{\tiny\,(100.0, 100.0)} & 63.6{\tiny\,(58.5, 69.3)} & \textbf{80.2}{\tiny\,(73.1, 87.1)} & \textbf{61.9}{\tiny\,(59.2, 64.4)} \\
\addlinespace
\multicolumn{10}{@{}l}{\textit{medical open-weight models}} \\
\quad HuatuoGPT-3-27B{\tiny\citep{chen2026huatuogpt3,freedom2026huatuogpt3}} & \textbf{78.0}{\tiny\,(73.9, 82.2)} & 31.1{\tiny\,(21.6, 41.2)} & \textbf{91.4}{\tiny\,(83.6, 97.3)} & 0.0{\tiny\,(0.0, 0.0)} & 27.8{\tiny\,(22.3, 33.0)} & 95.7{\tiny\,(85.7, 100.0)} & 45.1{\tiny\,(37.6, 54.3)} & 24.4{\tiny\,(16.7, 32.5)} & 58.7{\tiny\,(55.8, 61.6)} \\
\quad HealthGPT-Pro-27B{\tiny\citep{lin2025healthgpt,lintw2026healthgptpro}} & 59.9{\tiny\,(55.9, 64.2)} & 28.8{\tiny\,(20.9, 37.3)} & \textbf{91.4}{\tiny\,(84.8, 96.8)} & 0.0{\tiny\,(0.0, 0.0)} & 48.5{\tiny\,(41.0, 56.0)} & 30.4{\tiny\,(12.5, 50.0)} & 54.4{\tiny\,(46.4, 62.9)} & 14.0{\tiny\,(7.1, 20.6)} & 52.0{\tiny\,(49.1, 54.9)} \\
\quad MedGemma-27B{\tiny\citep{sellergren2025medgemma}} & 56.5{\tiny\,(52.2, 61.0)} & 31.8{\tiny\,(22.2, 41.2)} & 70.0{\tiny\,(61.9, 80.9)} & 0.0{\tiny\,(0.0, 0.0)} & 15.2{\tiny\,(10.2, 20.9)} & 95.7{\tiny\,(85.7, 100.0)} & 34.0{\tiny\,(26.3, 43.0)} & 12.8{\tiny\,(6.9, 19.4)} & 43.1{\tiny\,(39.9, 46.6)} \\
\quad Lingshu-I-8B{\tiny\citep{lasateam2025lingshu,lingshu2026lingshui8b}} & 55.7{\tiny\,(51.9, 59.4)} & 39.4{\tiny\,(31.0, 47.0)} & 81.4{\tiny\,(67.9, 91.3)} & 0.0{\tiny\,(0.0, 0.0)} & 10.1{\tiny\,(6.6, 13.9)} & 91.3{\tiny\,(77.8, 100.0)} & 34.0{\tiny\,(28.8, 39.0)} & 7.0{\tiny\,(1.6, 13.5)} & 42.8{\tiny\,(40.3, 45.4)} \\
\quad MedGemma-1.5-4B{\tiny\citep{sellergren2026medgemma}} & 51.7{\tiny\,(48.0, 55.5)} & 22.0{\tiny\,(15.0, 29.2)} & 60.0{\tiny\,(45.8, 71.4)} & 0.0{\tiny\,(0.0, 0.0)} & 18.2{\tiny\,(11.5, 25.3)} & 69.6{\tiny\,(50.0, 88.2)} & 15.0{\tiny\,(10.6, 20.1)} & 8.1{\tiny\,(3.1, 13.4)} & 36.4{\tiny\,(33.8, 39.2)} \\
\rowcolor{ocbHighlight}\quad AlphaCura-4B & 66.7{\tiny\,(61.4, 71.8)} & 31.8{\tiny\,(23.1, 41.2)} & 81.4{\tiny\,(70.0, 90.3)} & 0.0{\tiny\,(0.0, 0.0)} & 52.0{\tiny\,(44.8, 59.6)} & \textbf{100.0}{\tiny\,(100.0, 100.0)} & 63.1{\tiny\,(57.8, 69.3)} & 77.9{\tiny\,(67.9, 86.4)} & 61.6{\tiny\,(58.2, 65.1)} \\
\bottomrule
\end{tabular*}
\begin{tablenotes}[flushleft]
\scriptsize
\item[$\ddagger$] An independent board-certified clinician answered 129 questions from 18 test patients. Each question counts in the task column that matches its content.
\end{tablenotes}
\end{threeparttable}
\end{table*}

\nbf{Open-loop and closed-loop settings}
At each decision point, a vision-language model receives prior text records, earlier images (with their imaging reports hidden), and the questions with their options (Supp.~\S{}C.2). In the \emph{open-loop} setting, each input includes ground-truth earlier answers and the results of clinician-chosen tests, so an error at one task does not propagate to later tasks. In the \emph{closed-loop} setting~\citep{hager2024evaluation,liu2025medchain,nori2026sequential}, analogous to autoregressive rollout after ground-truth sequence training~\citep{bengio2015scheduled,ranzato2016sequence}, the input instead supplies the model's own earlier answers (with the rest of the record unchanged) or retains after a next-tests question only the results and images of model-chosen tests. All results are open-loop unless stated otherwise.

\nbf{Modality ablations}
To test whether models use each modality (\cref{tab:ablation}), we run paired open-loop ablations removing one source modality from the test questions that contain it: without the images ($n=597$), without laboratory results from the two most recent dates ($n=534$), or without linked pathology reports ($n=212$; summaries in other entries can remain, and a linked pathology report entry may carry procedural context). On questions with image-report pairs ($n=419$), we also replace the images with their corresponding imaging reports, which serve as the ground-truth source on the 132 scan-interpretation questions.

\nbf{Evaluation metrics}
We report \emph{accuracy} (\%): the share of questions matching the ground truth, requiring exact option-set match on multi-select questions. Because dominant outcomes (such as ``None of the above'' when no treatment modification is made) can make raw accuracy look high, we compare every model against the patient-blind \emph{most-frequent-answer baseline}, which always predicts the single most frequent answer of each question type among the 4,407 training questions. We compute 95\% confidence intervals (CIs) with a 10,000-resample patient-level bootstrap~\citep{efron1993introduction} and evaluate paired changes (computed before rounding) on the same resampled patients~\citep{lubonja2025auditing}; changes whose 95\% CI excludes zero are statistically significant. Single-choice balanced accuracy (across the 1,123 single-choice test questions) and multi-select F1 (across the 345 multi-select test questions) appear in Supp.~\S{}C.5, \S{}E.2.

\section{AlphaCura}
\label{sec:alphacura}

\subsection{Fine-Tuning on AlphaCura-DB}
AlphaCura is a set of vision-language models fine-tuned on the verified clinical findings and clinical decisions in AlphaCura-DB, without modifying the underlying models. Any vision-language model fine-tuned on AlphaCura-DB belongs to AlphaCura (Supp.~\S{}D.1); here we instantiate two lightweight open-weight models, MedGemma-1.5-4B~\citep{sellergren2026medgemma} and InternVL3.5-8B-Flash~\citep{wang2025internvl35}, as AlphaCura-4B and AlphaCura-8B by training language-model LoRA adapters~\citep{hu2022lora} with frozen vision encoders on the 1,510 decision points (4,407 questions) of the 395 training patients and selecting checkpoints by validation loss on the 129 validation patients (Supp.~\S{}D.2). Each input pairs dated text records with up to six $1024\times1024$ \emph{tiled images} ($4\times4$ grids of up to 16 images in temporal and slice order) to bound visual-token cost; adapters (rank 16, alpha 32) train for one epoch (189 steps) on assistant answer tokens only, with checkpoint selection across 502 validation inputs (1,466 questions; Supp.~\S{}D.2). Before and after fine-tuning, each model receives identical tiled images and constrained decoding on the 1,468 questions of the official test set (Supp.~\S{}D.3).

\subsection{AlphaCura Leads Clinical Decisions}
Fine-tuning on AlphaCura-DB yields large, consistent gains across both models (\cref{tab:finetuning}): AlphaCura-4B rises from 36.4\% to 61.6\% and AlphaCura-8B from 47.4\% to 61.9\% ($+26.1$ and $+15.1$ paired points with identical tiled images; Supp.~\S{}D.3). Both surpass all ten zero-shot models (\cref{sec:experiments}): AlphaCura-8B (\cref{fig:overview}) outperforms GPT-5.5 (50.3\%) by $+11.5$ points and HuatuoGPT-3-27B (58.7\%), a medical model three times its size, by $+3.2$ points. Image tiling does not explain this lead, as zero-shot InternVL3.5-8B-Flash scores 46.8\% with tiled images versus 47.4\% with separate images (Supp.~\S{}D.4).

Under tiled images, AlphaCura improves \emph{clinical findings} from 47.1\% to 62.9\% (AlphaCura-4B) and from 54.8\% to 63.3\% (AlphaCura-8B), while delivering its largest gains where zero-shot models fail: on \emph{clinical decisions}, AlphaCura-4B reaches 59.6\% and AlphaCura-8B 59.4\% (zero-shot separate images: 16.6\% and 33.9\%; tiled: 15.9\% and 33.2\%), beating the best zero-shot model (41.9\%) by $+17.7$ and $+17.5$ points and GPT-5.5 (27.7\%) by $+31.9$ and $+31.7$ points to match the 58.7\% baseline within the ground-truth review bound. Task by task, AlphaCura matches or exceeds all ten zero-shot models in 6 of 8 tasks, including all five tasks on clinical decisions: AlphaCura-8B lifts supportive care from 3.5\% to 80.2\% ($+55.8$ points above the best zero-shot model and $+20.9$ points above the 59.3\% baseline), later treatment from 46.6\% to 63.6\% ($+9.2$ points above the best zero-shot model), treatment intent to 100.0\% (23 of 23), and scan interpretation from 28.0\% to 43.9\% ($+4.5$ points above the best zero-shot model) while tying GPT-5.5 on next tests at 6.9\% (2 of 29), and AlphaCura-4B reaches 52.0\% on initial treatment ($+3.5$ points above the best zero-shot model). AlphaCura trails 27B zero-shot models only on diagnosis and staging (66.7\% and 64.6\% vs.\ 78.0\%) and follow-up imaging (81.4\% and 85.7\% vs.\ 91.4\%), and remains below the baseline on scan interpretation, initial and later treatment, and next tests. In an external 100-question CT-and-laboratory check across 20 patients on Gastric-X~\citep{li2026gastricx}, AlphaCura-4B shifts accuracy by only $+1$ point over zero-shot MedGemma-1.5-4B (35\% to 36\%, and 31.2\% for both checkpoints on a 16-patient T4 vs.\ T1--T3 staging probe; Supp.~\S{}D.5), confirming that language-model LoRA with frozen vision encoders learns longitudinal clinical decisions from text records rather than new 3D scan features. Two directions could add such features. Imaging reports~\citep{bassi2025learning,bassi2026report,bassi2025scaling} and longitudinal scans~\citep{bassi2026rtsuper} can supervise 3D vision models, and 3D encoders can be pre-trained on CT~\citep{li2024well}.

\section{Experiments}
\label{sec:experiments}

\subsection{Experimental Setup}
\label{sec:models}

We assign the 658 patients with questions to patient-disjoint, task-balanced training (395), validation (129), and official test (134 patients, 1,468 questions) splits (Supp.~\S{}C.2). We evaluate ten vision-language models zero-shot (\cref{tab:main_summary}): four general-purpose open-weight models (Qwen3.8-27B~\citep{qwen2026qwen38checkpoint}, Gemma-4-31B~\citep{gemmateam2026gemma4}, InternVL3.5-8B-Flash~\citep{wang2025internvl35}, and Gemma-3-27B~\citep{gemmateam2025gemma3}), five medical open-weight models (HuatuoGPT-3-27B~\citep{chen2026huatuogpt3,freedom2026huatuogpt3}, HealthGPT-Pro-27B~\citep{lin2025healthgpt,lintw2026healthgptpro}, MedGemma-27B~\citep{sellergren2025medgemma}, Lingshu-I-8B~\citep{lasateam2025lingshu,lingshu2026lingshui8b}, and MedGemma-1.5-4B~\citep{sellergren2026medgemma}), and one closed-source model, GPT-5.5 (\texttt{gpt-5.5-2026-04-24}, reasoning effort none, low verbosity). Open-weight models receive up to 85 sampled images of $448\times448$ pixels per decision point under greedy decoding (2,048-token limit; 4,096 with thinking mode for HuatuoGPT-3-27B), with JSON-schema constrained decoding using only question IDs and allowed options for InternVL3.5-8B-Flash, Lingshu-I-8B, both MedGemma models, and HuatuoGPT-3-27B after thinking; GPT-5.5 receives $4\times4$ tiled images of $1024\times1024$ pixels retaining all sampled images (Supp.~\S{}C.3). An independent board-certified clinician also answered block 1 of the test set (129 questions across 18 test patients, grouped into content-matched task columns; Supp.~\S{}C.4).

\subsection{Models Capture Findings, Not Decisions}
\label{sec:main_results}

\begin{figure}[t]
\centering
\includegraphics[width=\columnwidth]{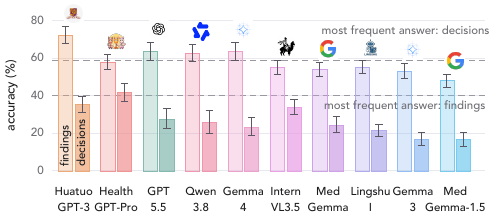}
\caption{\textbf{Zero-shot models beat the baseline on clinical findings (48.1\%--72.4\% vs.\ 40.0\%) but fall below it on clinical decisions (16.6\%--41.9\% vs.\ 58.7\%).} Paired bars show accuracy (\%) across the ten zero-shot models on 926 questions on clinical findings (light) and 542 on clinical decisions (dark), from 134 test patients. Whiskers are 95\% CIs, and gray dashed lines mark the most-frequent-answer baselines. Colors follow \cref{fig:overview}. Additional results and detailed tables are provided in Supp.~\S{}E.}
\label{fig:reasoning_results}
\end{figure}

Zero-shot rankings shift markedly between the two capabilities (\cref{fig:reasoning_results,tab:main_summary}). Overall, HuatuoGPT-3-27B leads zero-shot accuracy at 58.7\% (\cref{fig:overview}), followed by HealthGPT-Pro-27B (52.0\%), GPT-5.5 (50.3\%), and Qwen3.8-27B (49.0\%), while four of the ten models fall below the 46.9\% overall baseline. HuatuoGPT-3-27B leads on clinical findings (72.4\%, vs.\ 63.6\% for GPT-5.5), whereas HealthGPT-Pro-27B leads zero-shot models on clinical decisions (41.9\%, followed by HuatuoGPT-3-27B at 35.2\%, InternVL3.5-8B-Flash at 33.9\%, and GPT-5.5 at 27.7\%); among open-weight models, HuatuoGPT-3-27B ranks first on clinical findings and second on clinical decisions, HealthGPT-Pro-27B fourth and first, and Gemma-4-31B second and sixth.

Across individual tasks on clinical decisions (\cref{tab:main_summary}), no zero-shot model answers more than 2 of 29 next-test questions (at most 6.9\% for GPT-5.5 and 3.4\% among open-weight models), supportive care reaches at most 24.4\%, and initial (48.5\%) and later treatment (54.4\%) remain below the baseline (54.0\% and 64.6\%). Much of this deficit comes from the 221 questions on clinical decisions whose ground truth is ``None of the above'' (baseline 91.0\%, best zero-shot model 66.5\%), whereas on the 321 questions with a listed option, the baseline and best zero-shot model tie within the 8\% ground-truth review bound (36.4\% vs.\ 33.3\%; Supp.~\S{}E.1); conversely, on the 76 test questions where ``Cannot be determined'' applies, zero-shot models reach 22.4\%--85.5\% versus 0.0\% for the baseline (Supp.~\S{}E.5). On the 129-question clinician subset, the independent clinician shows the same drop from 44.4\% on clinical findings (83.3\% on follow-up imaging) to 14.0\% on clinical decisions (31.0\% overall, vs.\ 49.6\% baseline and 27.9\%--62.8\% across open-weight models; Supp.~\S{}C.4), reflecting strict exact-set scoring and center-specific tumor-board practice learned by AlphaCura (\cref{sec:alphacura}).

\subsection{Errors Pick Wrong or Extra Options}
\label{sec:failures}

\begin{figure}[t]
\centering
\includegraphics[width=\columnwidth]{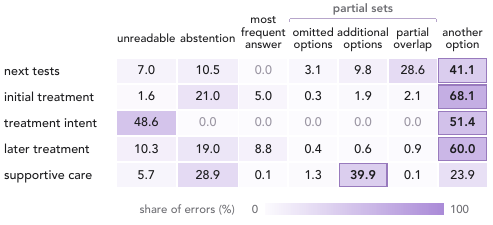}
\caption{\textbf{Initial- and later-treatment errors mostly select another option (68.1\% and 60.0\%), whereas supportive-care errors mostly add extra options (39.9\%).} Cells show percentages of errors pooled over the ten zero-shot models across the five tasks on clinical decisions (row denominators: 287, 1,494, 35, 1,394, and 760 errors; rows sum to 100\% before rounding). Outlines mark the most frequent category per task. Partial sets distinguish omitted options, additional options, and partial overlap; the most frequent answer comes from the training set. Unreadable outputs cannot be parsed into listed options and count as errors. An error differs from the ground truth; it is not a judgment of clinical acceptability. Additional results and detailed tables are provided in Supp.~\S{}F.}
\label{fig:failures}
\end{figure}

Pooling all 3,970 zero-shot errors across the five tasks on clinical decisions shows how error patterns vary by task (\cref{fig:failures}). Whereas initial- and later-treatment errors predominantly substitute another option altogether, supportive-care errors most often include all ground-truth options while adding extra options (303 of 760 errors), showing why multi-select evaluation benefits from separating omitted and additional options alongside exact accuracy (Supp.~\S{}E.2). On next tests, the three partial-set categories together account for 119 of 287 errors (41.5\%), nearly matching another option (41.1\%). Across all 3,970 errors on clinical decisions, 829 (20.9\%) are abstentions, selecting ``None of the above'' or ``Cannot be determined from the information given'' when a listed option applies (breakdowns by model and question type appear in Supp.~\S{}F.2).

\subsection{Models Rely on Records, Not Shortcuts}
\label{sec:shortcut}

\begin{table}[t]
\centering
\caption{\textbf{Without the patient record, accuracy drops below 24\% across all models, and shuffling option order changes accuracy by at most 2.5 points.} We report accuracy (\%) and 95\% CIs on all 1,468 test questions across the nine open-weight models and GPT-5.5. Open-loop: full input (\cref{fig:overview}). Options shuffled: options reordered except inherently ordered lists. Question only: questions and options without the record. Additional metrics are reported in Supp.~\S{}E.5.}
\label{tab:shortcut}
\scriptsize
\begin{tabular*}{\columnwidth}{@{\extracolsep{\fill}}lccc@{}}
\toprule
model & open-loop & options shuffled & question only \\
\midrule
\multicolumn{4}{@{}l}{\textit{general-purpose closed-source models}} \\
\quad GPT-5.5{\tiny\citep{openai2026gpt55}} & 50.3{\tiny\,(47.3, 53.6)} & 52.2{\tiny\,(49.0, 55.6)} & \phantom{0}3.9{\tiny\,(2.2, 5.9)} \\
\addlinespace
\multicolumn{4}{@{}l}{\textit{general-purpose open-weight models}} \\
\quad Qwen3.8-27B{\tiny\citep{qwen2026qwen38checkpoint}} & 49.0{\tiny\,(45.3, 52.9)} & 49.0{\tiny\,(45.2, 52.8)} & \phantom{0}8.2{\tiny\,(6.6, 9.8)} \\
\quad Gemma-4-31B{\tiny\citep{gemmateam2026gemma4}} & 48.7{\tiny\,(45.5, 52.1)} & 49.0{\tiny\,(45.8, 52.5)} & \phantom{0}5.2{\tiny\,(3.1, 7.7)} \\
\quad InternVL3.5-8B-Flash{\tiny\citep{wang2025internvl35}} & 47.4{\tiny\,(44.9, 50.1)} & 45.0{\tiny\,(42.3, 47.7)} & 22.9{\tiny\,(20.3, 25.4)} \\
\quad Gemma-3-27B{\tiny\citep{gemmateam2025gemma3}} & 39.9{\tiny\,(36.9, 42.9)} & 41.0{\tiny\,(38.1, 44.1)} & \phantom{0}8.1{\tiny\,(7.2, 9.0)} \\
\addlinespace
\multicolumn{4}{@{}l}{\textit{medical open-weight models}} \\
\quad HuatuoGPT-3-27B{\tiny\citep{chen2026huatuogpt3,freedom2026huatuogpt3}} & 58.7{\tiny\,(55.8, 61.6)} & 57.6{\tiny\,(54.5, 60.8)} & \phantom{0}5.2{\tiny\,(3.1, 7.7)} \\
\quad HealthGPT-Pro-27B{\tiny\citep{lin2025healthgpt,lintw2026healthgptpro}} & 52.0{\tiny\,(49.1, 54.9)} & 53.5{\tiny\,(50.8, 56.4)} & 19.6{\tiny\,(16.7, 22.5)} \\
\quad MedGemma-27B{\tiny\citep{sellergren2025medgemma}} & 43.1{\tiny\,(39.9, 46.6)} & 44.1{\tiny\,(40.9, 47.5)} & 16.1{\tiny\,(13.9, 18.4)} \\
\quad Lingshu-I-8B{\tiny\citep{lasateam2025lingshu,lingshu2026lingshui8b}} & 42.8{\tiny\,(40.3, 45.4)} & 42.7{\tiny\,(39.9, 45.5)} & 23.5{\tiny\,(21.6, 25.4)} \\
\quad MedGemma-1.5-4B{\tiny\citep{sellergren2026medgemma}} & 36.4{\tiny\,(33.8, 39.2)} & 35.9{\tiny\,(33.3, 38.6)} & 20.3{\tiny\,(18.2, 22.4)} \\
\bottomrule
\end{tabular*}
\end{table}

Before asking which clinical modalities drive predictions, we verify that models cannot answer AlphaCura-DB questions through language priors or option-order heuristics~\citep{goyal2017making,agrawal2018dont,geirhos2020shortcut,chen2024we,yue2025mmmupro} across two shortcut controls (\cref{tab:shortcut}; Supp.~\S{}E.5). Giving only the questions and options without the patient record~\citep{gururangan2018annotation} causes all ten zero-shot models to fall to 3.9\%--23.5\% (from 36.4\%--58.7\% open-loop, including 3.9\% for GPT-5.5 and 5.2\% for HuatuoGPT-3-27B), confirming that uniform prompts and closed option lists do not leak the ground truth. Reordering non-ordered options~\citep{liu2024mmbench,zheng2024large} leaves every model within its open-loop 95\% CI, ruling out positional bias.

\subsection{Models Rely on Text Records, Not Images}
\label{sec:ablation}

\begin{table*}[t]
\centering
\caption{\textbf{Removing the images changes accuracy by at most 5.2 points, whereas replacing images with imaging reports raises accuracy by 14.3 to 26.5 points.} Each pair of columns gives open-loop accuracy (\%) and 95\% CIs with and without one modality on the $n$ test questions whose input contains it: images, recent laboratory results (two most recent dates), or linked pathology reports; the last pair compares scans given as images versus imaging reports. The most-frequent-answer baseline does not use the patient input. Additional metrics are reported in Supp.~\S{}E.3--\S{}E.6.}
\label{tab:ablation}
\scriptsize
\begin{tabular*}{\textwidth}{@{\hspace{\tabcolsep}\extracolsep{\fill}}lcccccccc}
\toprule
 & \multicolumn{2}{c}{images ($n$ = 597)} & \multicolumn{2}{c}{laboratory results ($n$ = 534)} & \multicolumn{2}{c}{pathology reports ($n$ = 212)} & \multicolumn{2}{c}{scans ($n$ = 419)} \\
\cmidrule(lr){2-3}\cmidrule(lr){4-5}\cmidrule(lr){6-7}\cmidrule(lr){8-9}
model & with & without & with & without & with & without & as images & as reports \\
\midrule
most frequent answer & 50.4{\tiny\,(46.3, 54.7)} & -- & 49.8{\tiny\,(46.0, 53.5)} & -- & 49.1{\tiny\,(43.3, 54.9)} & -- & 50.4{\tiny\,(45.3, 55.3)} & -- \\
\midrule
\multicolumn{9}{@{}l}{\textit{general-purpose closed-source models}} \\
\quad GPT-5.5{\tiny\citep{openai2026gpt55}} & 41.0{\tiny\,(35.5, 46.4)} & 35.8{\tiny\,(30.1, 41.5)} & 55.6{\tiny\,(50.3, 60.8)} & 51.9{\tiny\,(46.4, 57.0)} & 43.9{\tiny\,(37.0, 50.9)} & 42.5{\tiny\,(36.2, 48.5)} & 40.3{\tiny\,(33.8, 46.6)} & 61.1{\tiny\,(55.3, 66.5)} \\
\addlinespace
\multicolumn{9}{@{}l}{\textit{general-purpose open-weight models}} \\
\quad Qwen3.8-27B{\tiny\citep{qwen2026qwen38checkpoint}} & 44.2{\tiny\,(38.3, 49.7)} & 45.7{\tiny\,(39.8, 51.5)} & 55.1{\tiny\,(49.4, 60.7)} & 53.7{\tiny\,(48.5, 58.7)} & 50.5{\tiny\,(40.3, 60.2)} & 46.2{\tiny\,(37.0, 55.5)} & 49.2{\tiny\,(43.2, 54.5)} & 63.5{\tiny\,(57.2, 69.1)} \\
\quad Gemma-4-31B{\tiny\citep{gemmateam2026gemma4}} & 36.3{\tiny\,(31.2, 41.3)} & 36.7{\tiny\,(31.1, 42.3)} & 56.4{\tiny\,(50.5, 62.3)} & 53.4{\tiny\,(47.7, 59.2)} & 43.4{\tiny\,(36.0, 51.5)} & 41.5{\tiny\,(34.5, 49.1)} & 36.5{\tiny\,(30.7, 41.8)} & 59.9{\tiny\,(53.9, 65.3)} \\
\quad InternVL3.5-8B-Flash{\tiny\citep{wang2025internvl35}} & 41.7{\tiny\,(36.9, 46.5)} & 38.5{\tiny\,(33.2, 44.1)} & 48.5{\tiny\,(44.6, 52.6)} & 48.9{\tiny\,(44.9, 53.0)} & 50.0{\tiny\,(43.4, 57.6)} & 49.5{\tiny\,(42.9, 57.1)} & 39.6{\tiny\,(33.6, 45.4)} & 60.1{\tiny\,(54.5, 65.5)} \\
\quad Gemma-3-27B{\tiny\citep{gemmateam2025gemma3}} & 32.7{\tiny\,(27.8, 37.5)} & 30.2{\tiny\,(25.5, 34.8)} & 39.3{\tiny\,(34.4, 44.4)} & 38.4{\tiny\,(33.5, 43.4)} & 45.8{\tiny\,(38.9, 52.3)} & 39.2{\tiny\,(33.0, 45.6)} & 31.5{\tiny\,(25.8, 37.0)} & 58.0{\tiny\,(51.8, 63.8)} \\
\addlinespace
\multicolumn{9}{@{}l}{\textit{medical open-weight models}} \\
\quad HuatuoGPT-3-27B{\tiny\citep{chen2026huatuogpt3,freedom2026huatuogpt3}} & 52.6{\tiny\,(47.9, 57.0)} & 52.8{\tiny\,(48.4, 56.9)} & 65.2{\tiny\,(60.8, 69.4)} & 63.7{\tiny\,(58.9, 68.1)} & 55.7{\tiny\,(48.8, 62.4)} & 57.1{\tiny\,(50.0, 63.8)} & 51.8{\tiny\,(46.3, 57.1)} & 70.2{\tiny\,(64.8, 74.8)} \\
\quad HealthGPT-Pro-27B{\tiny\citep{lin2025healthgpt,lintw2026healthgptpro}} & 44.4{\tiny\,(40.2, 48.5)} & 41.2{\tiny\,(35.8, 46.5)} & 53.0{\tiny\,(48.3, 57.5)} & 51.3{\tiny\,(46.8, 55.8)} & 57.5{\tiny\,(50.4, 65.5)} & 56.6{\tiny\,(48.8, 64.7)} & 45.8{\tiny\,(40.6, 50.9)} & 64.7{\tiny\,(58.6, 70.2)} \\
\quad MedGemma-27B{\tiny\citep{sellergren2025medgemma}} & 43.0{\tiny\,(37.9, 48.3)} & 39.9{\tiny\,(34.5, 45.2)} & 44.8{\tiny\,(39.9, 49.7)} & 44.8{\tiny\,(40.2, 49.6)} & 45.8{\tiny\,(37.9, 53.8)} & 44.8{\tiny\,(38.1, 52.3)} & 42.0{\tiny\,(36.1, 48.0)} & 59.9{\tiny\,(53.9, 65.6)} \\
\quad Lingshu-I-8B{\tiny\citep{lasateam2025lingshu,lingshu2026lingshui8b}} & 37.4{\tiny\,(33.1, 41.5)} & 40.0{\tiny\,(35.1, 44.9)} & 43.3{\tiny\,(39.5, 47.2)} & 43.4{\tiny\,(39.4, 47.5)} & 40.6{\tiny\,(34.6, 46.9)} & 41.5{\tiny\,(35.4, 48.1)} & 36.8{\tiny\,(32.7, 40.7)} & 54.2{\tiny\,(48.9, 59.2)} \\
\quad MedGemma-1.5-4B{\tiny\citep{sellergren2026medgemma}} & 32.8{\tiny\,(28.0, 37.3)} & 31.3{\tiny\,(26.3, 36.3)} & 35.2{\tiny\,(31.1, 39.4)} & 35.2{\tiny\,(31.4, 39.1)} & 42.5{\tiny\,(35.6, 49.7)} & 39.6{\tiny\,(32.9, 47.0)} & 33.2{\tiny\,(27.7, 38.5)} & 49.6{\tiny\,(43.5, 55.9)} \\
\bottomrule
\end{tabular*}
\end{table*}

Although models depend on the patient record (\cref{sec:shortcut}), modality ablations show that they extract almost all zero-shot signal from text records rather than images (\cref{tab:ablation}). Across the 597 test questions with images, removing the images shifts accuracy by $-3.2$ to $+2.7$ points across the nine open-weight models (four gain slightly) and by $-5.2$ points for GPT-5.5, reaching statistical significance for only four of ten models (GPT-5.5, InternVL3.5-8B-Flash, MedGemma-27B, and Gemma-3-27B; Supp.~\S{}E.3); similarly, standalone scan interpretation from a single scan's images (12.1\%--39.4\%) trails the 49.2\% baseline across all ten models (\cref{tab:main_summary}). By contrast, task-specific 3D models detect tumors on CT with high sensitivity~\citep{liu2023clip,liu2024universal,li2026early}. Removing recent laboratory results ($-3.7$ to $+0.4$ points; significant only for Gemma-4-31B) or linked pathology reports ($-6.6$ to $+1.4$ points; significant only for Gemma-3-27B) also leaves most models unchanged, partly because later clinical entries summarize earlier laboratory results and pathology reports.

Replacing images with their corresponding imaging reports on the 419 paired questions moves eight of ten models from below to above the 50.4\% baseline (\cref{tab:ablation}, $+20.8$ points for GPT-5.5). Decomposing this gain shows that it concentrates on clinical findings ($+20.3$ to $+38.2$ points across open-weight models on 296 questions), and specifically on the 132 scan-interpretation questions ($+33.3$ to $+71.2$ points) whose ground truth derives from those reports. Outside scan interpretation ($+1.0$ to $+10.1$ points on 287 questions) and on clinical decisions ($-8.1$ to $+7.3$ points on 123 questions; Supp.~\S{}E.6), even expert imaging reports do not improve zero-shot clinical decisions.

\subsection{Missed Next Tests Degrade Diagnosis}
\label{sec:closed_loop}

\begin{figure}[t]
\centering
\includegraphics[width=\columnwidth]{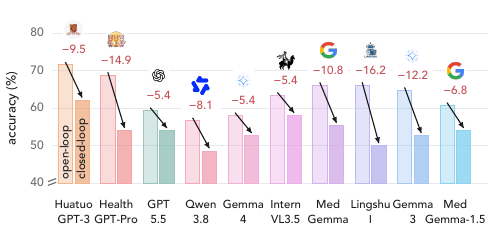}
\caption{\textbf{Restricting closed-loop records to model-chosen tests reduces diagnosis and staging accuracy by 5.4 to 16.2 points across all models.} Light bars: open-loop, with the results and images of the tests that the clinicians chose. Dark bars: closed-loop, with only those of the tests that the model chose itself; the earlier record is identical in both. We report accuracy (\%) on a case study of 74 questions from 12 test patients across the ten zero-shot models. Arrows and red numbers show percentage-point changes; the axis starts at 40\%. Colors follow \cref{fig:overview}. Additional results and detailed tables are provided in Supp.~\S{}E.4.}
\label{fig:sequential}
\end{figure}

Finally, we evaluate how upstream errors propagate in sequential care (\cref{fig:sequential}; Supp.~\S{}E.4).

When the closed-loop input replaces only stated earlier answers with the model's own predictions while keeping clinician-chosen test results intact, accuracy on 346 downstream questions shifts non-significantly ($-1.4$ to $+1.4$ points across all ten zero-shot models), and combining earlier-answer replacement with image, laboratory, or pathology removal produces no significant interaction ($-2.9$ to $+1.4$ points across all nine tests on HealthGPT-Pro-27B, Gemma-4-31B, and GPT-5.5), because later entries still retain the results and images of the clinicians' chosen tests.

By contrast, across all ten zero-shot models, 287 of 290 answers on next tests are errors (only GPT-5.5 and Gemma-4-31B match any clinician test order). When the closed-loop record after the next-tests question retains only the results and images of model-chosen tests across 74 downstream questions from 12 test patients, diagnosis and staging accuracy drops across all ten models (\cref{fig:sequential}), including $-5.4$ points for GPT-5.5 (59.5\% to 54.1\%) and statistically significant losses for Lingshu-I-8B ($-16.2$ points), HealthGPT-Pro-27B ($-14.9$), and Gemma-3-27B ($-12.2$): missing the clinicians' diagnostic tests deprives later decision points of the evidence required for diagnosis and staging.

\section{Conclusion}
\label{sec:conclusion}

We introduced AlphaCura-DB, curating 7,341 verified questions at 2,514 dated decision points from the longitudinal 3D scans, reports, laboratory results, and tumor-board decisions of 718 cancer patients, together with AlphaCura, a set of vision-language models fine-tuned on AlphaCura-DB. Across ten zero-shot vision-language models and an independent clinician reader study, existing models capture clinical findings in text records but fail on clinical decisions and make minimal use of the images. Fine-tuning on AlphaCura-DB yields state-of-the-art lightweight AlphaCura models, reaching up to 61.9\% overall accuracy and 59.6\% on clinical decisions to surpass every zero-shot model, while exposing two open challenges for future vision-language models: reading 3D scans directly without imaging reports and selecting next diagnostic tests in the closed-loop setting.

\section*{Acknowledgement}
This work was supported by the Lustgarten Foundation for Pancreatic Cancer Research and National Science Center, Poland 2025/57/B/ST6/03100. We would like to thank the Johns Hopkins Research IT team in \href{https://researchit.jhu.edu/}{IT@JH} for their support and infrastructure resources where some of these analyses were conducted; especially \href{https://researchit.jhu.edu/research-hpc/}{DISCOVERY HPC}. We thank Jaimie Patterson for writing a \href{}{news article} about this project. Paper content is covered by patents pending.

{\small
\bibliographystyle{ieeenat_fullname}
\bibliography{refs,zzhou}
}

\clearpage
\maketitlesupplementary
\setcounter{section}{0}
\setcounter{table}{0}
\setcounter{figure}{0}
\renewcommand{\thesection}{\Alph{section}}
\renewcommand{\thetable}{S\arabic{table}}
\renewcommand{\thefigure}{S\arabic{figure}}
\renewcommand{\theHsection}{supp.\Alph{section}}
\renewcommand{\theHtable}{supp.\arabic{table}}
\renewcommand{\theHfigure}{supp.\arabic{figure}}
\hyphenation{Med-Gemma Alpha-Cura Health-GPT}
\renewcommand{\topfraction}{0.92}
\renewcommand{\dbltopfraction}{0.92}
\renewcommand{\textfraction}{0.06}
\renewcommand{\floatpagefraction}{0.70}
\renewcommand{\dblfloatpagefraction}{0.60}
\setcounter{topnumber}{3}
\setcounter{dbltopnumber}{3}

\noindent\textbf{Overview of Supplementary Material.}
This document follows the main paper:
\begin{itemize}[leftmargin=*,nosep,itemsep=1.5pt]
    \item \textbf{\Cref{sec:supp_related} (\S{}2):} Extended benchmark survey and dataset comparison (\cref{tab:supp_comparison}).
    \item \textbf{\Cref{sec:supp_dataset} (\S{}3):} Ethics and de-identification (\S\ref{sec:supp_ethics}), curation and clinician audit (\S\ref{sec:supp_curation}), and terminology, cohort statistics, and agreement (\S\ref{sec:supp_statistics}; \cref{tab:supp_terms,tab:supp_stats,tab:supp_agreement}).
    \item \textbf{\Cref{sec:supp_protocol} (\S{}4, \S{}6.1):} Tasks and closed option lists (\S\ref{sec:supp_answer_lists}; \cref{tab:supp_steps,tab:answer_type_mapping}), splits and paired inputs (\S\ref{sec:supp_splits}), model interfaces and image preparation (\S\ref{sec:supp_decoding}), clinician reader study (\S\ref{sec:supp_reader}), and metrics (\S\ref{sec:supp_scoring}).
    \item \textbf{\Cref{sec:supp_alphacura} (\S{}5):} All nine AlphaCura models (\S\ref{sec:supp_alphacura_models}--\S\ref{sec:supp_alphacura_results}; \cref{tab:supp_sft_tasks,fig:supp_alphacura_performance}), separate-image vs.\ tiled-image control (\S\ref{sec:supp_alphacura_controls}; \cref{fig:supp_separate_images}), and external transfer on MTBBench and Gastric-X (\S\ref{sec:supp_alphacura_external}; \cref{fig:supp_external_transfer}).
    \item \textbf{\Cref{sec:supp_results} (\S{}6):} Overall, findings, and decision metrics (\S\ref{sec:supp_group_results}; \cref{tab:supp_group_cis}), per-question-type breakdowns (\S\ref{sec:supp_secondary}; \cref{fig:supp_question_type_results}), modality ablations (\S\ref{sec:supp_modalities}), closed-loop evaluations (\S\ref{sec:supp_sequential}), shortcut controls (\S\ref{sec:supp_controls}), and imaging-report substitutions (\S\ref{sec:supp_reports}), shown in \cref{fig:supp_input_changes,fig:supp_reports_by_task}.
    \item \textbf{\Cref{sec:supp_failures} (\S{}6.3):} Error taxonomy and breakdowns (\S\ref{sec:supp_error_categories}, \S\ref{sec:supp_error_breakdowns}; \cref{fig:supp_errors_by_task,fig:supp_errors_by_model}).
    \item \textbf{\Cref{sec:supp_limitations}:} Study scope and limitations.
\end{itemize}

\section{Extended Related Work and Benchmark Comparison}
\label{sec:supp_related}

\nbf{Medical vision-language models}
Generalist medical AI aims to unify clinical modalities~\citep{moor2023foundation}, yet existing medical vision-language models focus on 2D chest X-rays and biomedical figures~\citep{li2024llava,chen2024chexagent}, histopathology~\citep{huang2023plip,lu2024conch}, dermatology~\citep{zhou2024skingpt}, or single-scan 2D/3D radiology~\citep{bai2024m3d,hamamci2024ct2rep,wu2025towards,hamamci2026generalist,blankemeier2026merlin}. Models that draft chest X-ray reports~\citep{tanno2024collaboration}, solve exam vignettes~\citep{nori2023capabilities}, invoke clinical tools~\citep{chen2026meissa}, or train visual encoders from imaging reports~\citep{bassi2025learning,bassi2026report} likewise evaluate isolated modalities or single timepoints rather than longitudinal cancer treatment decisions.

\nbf{Benchmarks, agents, and clinical datasets}
Complementing Section~2 of the main paper, \cref{tab:supp_comparison} compares AlphaCura-DB against 39 benchmarks and datasets. Existing medical QA benchmarks test biomedical abstracts~\citep{jin2019pubmedqa}, exam vignettes~\citep{jin2021disease,zuo2025medxpertqa}, pooled 2D images~\citep{hu2024omnimedvqa,chen2024gmai,tu2024towards}, single- or two-timepoint 3D CT~\citep{zhang2024radgenome,gai20253drad,tang2026ctdeltabench}, published case reports~\citep{wang2026liveclin}, or brief text summaries~\citep{cai2024medbench}, while sequential clinical-agent benchmarks simulate encounters or test ordering without pairing longitudinal 3D scans and multi-date oncology records~\citep{li2024agenthospital,fan2025aihospital,almansoori2025medagentsim,schmidgall2026agentclinic,nori2026sequential,jiang2025medagentbench,yan2025clinicallab,liu2025medchain,hager2024evaluation,sun2026mmedagentbench}. Clinical and radiology cohorts link imaging to coded procedures, billing claims, or single-scan reports without pathology, laboratory histories, or treatment-decision questions~\citep{sudlow2015uk,warren2002overview,hamamci2026generalist,blankemeier2026merlin,bassi2025radgpt}. In oncology, archival cohorts store scans, pathology, genomics, or NLP histories without complete multimodal records or decision-point questions~\citep{clark2013cancer,grossberg2018imaging,saha2018machine,welch2024radcure,weinstein2013cancer,liu2018integrated,jee2024automated,dorrich2025hancock,mendes2026realworld,li2026cancerverse,li2026radthinking}, and oncology benchmarks evaluate single-timepoint CT and laboratory results~\citep{li2026gastricx}, TCGA/TCIA 2D slices and ROIs~\citep{munir2026oncotriad}, text-only records or guideline plans~\citep{vasilev2025mtbbench,hao2026lungcure,zhang2026patient}, slide crops and case summaries~\citep{li2026opentumorboard}, fictional 2D-slice cases~\citep{ferber2025development}, or CT response simulation~\citep{yang2025medical}. AlphaCura-DB combines multi-site longitudinal 3D scans, imaging and pathology reports, laboratory results, closed-loop test selection, and verified tumor-board treatment decisions across the same patients.

\begin{table*}[t]
\centering
\caption{\textbf{AlphaCura-DB is the only resource among 40 medical benchmarks and datasets combining longitudinal 3D scans, clinical reports, laboratory results, closed-loop test selection, and tumor-board treatment decisions across the same patients.} Columns separate cohort provenance, modalities in the \emph{linked patient record}, and \emph{benchmark evaluation} properties. $\checkmark$: included; ($\checkmark$): partial (e.g., 2D slices, case figures, slide crops, or $<10\%$ 3D coverage; report impressions/captions; histology ROIs without report text; short summaries; two-timepoint pairs; or multi-turn memory without restricting test results to model-chosen tests); CXR: 2D chest X-rays only; --: absent/unstated. Cancer sites: -- non-oncology, 1 single site, multi: multiple sites (26 named sites across 718 AlphaCura-DB patients; 658 contribute 7,341 verified questions). New data: newly released primary hospital records. Treatment decisions: benchmark questions querying treatment decisions ($^*$guideline-written/checked plans; $^\S$open-ended rubric, free text, or fictional cases; $^\dagger$concurrent work).}
\label{tab:supp_comparison}
\scriptsize
\setlength{\tabcolsep}{2.2pt}
\begin{tabular*}{\textwidth}{@{\hspace{\tabcolsep}\extracolsep{\fill}}lcccccccccccc}
\toprule
 & & & & \multicolumn{5}{c}{linked patient record} & \multicolumn{4}{c}{benchmark evaluation} \\
\cmidrule(lr){5-9}\cmidrule(lr){10-13}
benchmark or dataset & patients & \makecell[b]{new\\data} & \makecell[b]{cancer\\sites} & \makecell[b]{3D\\scans} & \makecell[b]{imaging\\reports} & \makecell[b]{pathology\\reports} & \makecell[b]{lab\\results} & \makecell[b]{recorded\\treatments} & \makecell[b]{longi-\\tudinal} & \makecell[b]{closed-\\loop} & \makecell[b]{treatment\\decisions} & questions \\
\midrule
\multicolumn{13}{@{}l}{\textit{medical VQA and question-answering benchmarks}} \\
\quad VQA-RAD (\citeyear{lau2018dataset}) & -- & -- & -- & ($\checkmark$) & -- & -- & -- & -- & -- & -- & -- & 3,515 \\
\quad PathVQA (\citeyear{he2020pathvqa}) & -- & -- & -- & -- & -- & ($\checkmark$) & -- & -- & -- & -- & -- & 32,799 \\
\quad MedQA (\citeyear{jin2021disease}) & -- & -- & -- & -- & -- & -- & -- & -- & -- & -- & -- & 61,097 \\
\quad EHRXQA (\citeyear{bae2023ehrxqa}) & -- & -- & -- & CXR & -- & -- & ($\checkmark$) & ($\checkmark$) & ($\checkmark$) & -- & -- & 46,152 \\
\quad MedBench (\citeyear{cai2024medbench}) & 701 & -- & -- & -- & ($\checkmark$) & -- & ($\checkmark$) & ($\checkmark$) & -- & -- & ($\checkmark$) & 40,041 \\
\quad M3D (\citeyear{bai2024m3d}) & -- & -- & -- & $\checkmark$ & ($\checkmark$) & -- & -- & -- & -- & -- & -- & 510K \\
\quad 3D-RAD (\citeyear{gai20253drad}) & -- & -- & -- & $\checkmark$ & -- & -- & -- & -- & ($\checkmark$) & -- & -- & -- \\
\quad LiveClin (\citeyear{wang2026liveclin}) & 1,407 & -- & ($\checkmark$) & ($\checkmark$) & ($\checkmark$) & ($\checkmark$) & ($\checkmark$) & ($\checkmark$) & -- & -- & ($\checkmark$) & 6,605 \\
\quad CT-$\Delta$Bench (\citeyear{tang2026ctdeltabench}) & 2,807 & -- & -- & $\checkmark$ & $\checkmark$ & -- & -- & -- & ($\checkmark$) & -- & -- & -- \\
\quad DeepTumorVQA (\citeyear{chen2026deeptumorvqa}) & -- & -- & multi & $\checkmark$ & ($\checkmark$) & -- & -- & -- & -- & -- & -- & 476K \\
\addlinespace
\multicolumn{13}{@{}l}{\textit{sequential clinical agent benchmarks}} \\
\quad Agent Hospital (\citeyear{li2024agenthospital}) & virtual & -- & -- & -- & -- & -- & -- & -- & -- & $\checkmark$ & ($\checkmark$)$^\S$ & -- \\
\quad MIMIC-CDM (\citeyear{hager2024evaluation}) & 2,400 & -- & -- & -- & $\checkmark$ & -- & $\checkmark$ & ($\checkmark$) & -- & $\checkmark$ & $\checkmark^*$ & -- \\
\quad AI Hospital (\citeyear{fan2025aihospital}) & 506 & -- & -- & -- & ($\checkmark$) & -- & ($\checkmark$) & -- & -- & $\checkmark$ & ($\checkmark$)$^\S$ & -- \\
\quad ClinicalLab (\citeyear{yan2025clinicallab}) & 1,500 & $\checkmark$ & -- & -- & $\checkmark$ & -- & $\checkmark$ & -- & -- & $\checkmark$ & $\checkmark^\S$ & -- \\
\quad MedChain (\citeyear{liu2025medchain}) & 12,163 & -- & -- & ($\checkmark$) & ($\checkmark$) & -- & ($\checkmark$) & ($\checkmark$) & -- & $\checkmark$ & $\checkmark^\S$ & -- \\
\quad MedAgentBench (\citeyear{jiang2025medagentbench}) & 100 & -- & -- & -- & ($\checkmark$) & -- & $\checkmark$ & $\checkmark$ & ($\checkmark$) & $\checkmark$ & ($\checkmark$)$^\S$ & 300 \\
\quad AgentClinic (\citeyear{schmidgall2026agentclinic}) & -- & -- & -- & ($\checkmark$) & -- & -- & ($\checkmark$) & -- & -- & $\checkmark$ & -- & -- \\
\quad MAI-DxO / SDBench (\citeyear{nori2026sequential}) & 304 & -- & -- & -- & ($\checkmark$) & ($\checkmark$) & ($\checkmark$) & -- & -- & $\checkmark$ & -- & 304 \\
\quad MMedAgentBench (\citeyear{sun2026mmedagentbench}) & 150+ & $\checkmark$ & -- & ($\checkmark$) & ($\checkmark$) & -- & ($\checkmark$) & -- & -- & $\checkmark$ & ($\checkmark$)$^\S$ & 500+ \\
\addlinespace
\multicolumn{13}{@{}l}{\textit{clinical and 3D imaging datasets}} \\
\quad UK Biobank (\citeyear{sudlow2015uk}) & 500K & $\checkmark$ & -- & ($\checkmark$) & -- & -- & $\checkmark$ & ($\checkmark$) & $\checkmark$ & -- & -- & -- \\
\quad MIMIC-IV + CXR (\citeyear{johnson2023mimic,johnson2019mimic}) & 180K & $\checkmark$ & -- & CXR & $\checkmark$ & -- & $\checkmark$ & $\checkmark$ & $\checkmark$ & -- & -- & -- \\
\quad INSPECT (\citeyear{huang2023inspect}) & 19,402 & $\checkmark$ & -- & $\checkmark$ & $\checkmark$ & -- & ($\checkmark$) & ($\checkmark$) & $\checkmark$ & -- & -- & -- \\
\quad CT-RATE / CT-CHAT (\citeyear{hamamci2026generalist}) & 21,304 & $\checkmark$ & -- & $\checkmark$ & $\checkmark$ & -- & -- & -- & -- & -- & -- & 2.7M \\
\quad Merlin (\citeyear{blankemeier2026merlin}) & 18,321 & $\checkmark$ & -- & $\checkmark$ & $\checkmark$ & -- & -- & -- & -- & -- & -- & -- \\
\quad RadGPT (\citeyear{bassi2025radgpt}) & -- & -- & multi & $\checkmark$ & $\checkmark$ & -- & -- & -- & -- & -- & -- & -- \\
\addlinespace
\multicolumn{13}{@{}l}{\textit{oncology datasets and benchmarks}} \\
\quad TCGA (\citeyear{weinstein2013cancer,liu2018integrated}) & 11K & $\checkmark$ & multi & ($\checkmark$) & -- & $\checkmark$ & -- & ($\checkmark$) & ($\checkmark$) & -- & -- & -- \\
\quad RADCURE (\citeyear{welch2024radcure}) & 3,346 & $\checkmark$ & 1 & $\checkmark$ & -- & -- & -- & $\checkmark$ & ($\checkmark$) & -- & -- & -- \\
\quad MSK-CHORD (\citeyear{jee2024automated}) & 24,950 & $\checkmark$ & multi & -- & ($\checkmark$) & $\checkmark$ & -- & $\checkmark$ & $\checkmark$ & -- & -- & -- \\
\quad HANCOCK (\citeyear{dorrich2025hancock}) & 763 & $\checkmark$ & 1 & -- & -- & $\checkmark$ & $\checkmark$ & $\checkmark$ & ($\checkmark$) & -- & -- & -- \\
\quad CancerVerse (\citeyear{li2026cancerverse}) & 13,863 & $\checkmark$ & multi & $\checkmark$ & $\checkmark$ & ($\checkmark$) & -- & -- & $\checkmark$ & -- & -- & -- \\
\quad MMIST-LUNG (\citeyear{mendes2026realworld}) & 1,365 & -- & 1 & ($\checkmark$) & -- & ($\checkmark$) & -- & $\checkmark$ & $\checkmark$ & -- & -- & -- \\
\quad RadThinking (\citeyear{li2026radthinking}) & 9,131 & -- & multi & $\checkmark$ & $\checkmark$ & ($\checkmark$) & -- & ($\checkmark$) & $\checkmark$ & -- & -- & -- \\
\quad Ferber et al.\ (\citeyear{ferber2025development}) & 20 & -- & multi & ($\checkmark$) & -- & ($\checkmark$) & ($\checkmark$) & ($\checkmark$) & ($\checkmark$) & ($\checkmark$) & $\checkmark^\S$ & -- \\
\quad MTBBench (\citeyear{vasilev2025mtbbench}) & 66 & -- & multi & -- & ($\checkmark$) & $\checkmark$ & ($\checkmark$) & ($\checkmark$) & ($\checkmark$) & ($\checkmark$) & -- & 573 \\
\quad Gastric-X (\citeyear{li2026gastricx}) & 1.7K & $\checkmark$ & 1 & $\checkmark$ & $\checkmark$ & $\checkmark$ & $\checkmark$ & $\checkmark$ & -- & -- & -- & 26,760 \\
\quad LungCURE (\citeyear{hao2026lungcure})$^*$ & 1,000 & $\checkmark$ & 1 & -- & $\checkmark$ & $\checkmark$ & $\checkmark$ & ($\checkmark$) & -- & ($\checkmark$) & $\checkmark^*$ & -- \\
\quad OncoTriad-QA (\citeyear{munir2026oncotriad}) & 9,281 & -- & multi & ($\checkmark$) & -- & ($\checkmark$) & -- & ($\checkmark$) & -- & -- & -- & 86.1K \\
\quad OpenTumorBoard (\citeyear{li2026opentumorboard})$^\dagger$ & 611 & -- & multi & ($\checkmark$) & ($\checkmark$) & ($\checkmark$) & -- & ($\checkmark$) & ($\checkmark$) & -- & $\checkmark$ & 16,215 \\
\quad NPC-RubricBench (\citeyear{zhang2026patient})$^\dagger$ & 405 & -- & 1 & -- & $\checkmark$ & $\checkmark$ & $\checkmark$ & $\checkmark$ & $\checkmark$ & -- & $\checkmark^\S$ & -- \\
\ocbshaderow\quad AlphaCura-DB (ours) & 718 & $\checkmark$ & 26 & $\checkmark$ & $\checkmark$ & $\checkmark$ & $\checkmark$ & $\checkmark$ & $\checkmark$ & $\checkmark$ & $\checkmark$ & 7,341 \\
\bottomrule
\end{tabular*}
\end{table*}

\section{AlphaCura-DB Details and Statistics}
\label{sec:supp_dataset}

\subsection{Source, Ethics, De-identification, and Cohort Breakdown}
\label{sec:supp_ethics}
AlphaCura-DB is curated from retrospective hospital records of 718 patients evaluated for cancer at a national cancer center (National Research Oncology Center), approved by its institutional ethics committee with waived informed consent for de-identified records. Before annotation, patient and clinician identifiers, birth dates, and contact details were replaced with placeholders in text and stripped from DICOM headers, and all scans were screened for burned-in pixel text. Internal timestamps preserve exact event ordering; in the public release under a research data-use agreement, dates within each record are shifted by a single patient-specific random offset to preserve exact day intervals without exposing calendar dates. Source records in Russian were translated into English by a large language model and verified during deterministic quote checking and clinician review.

Across the 718 patients, 705 have a tumor spanning 26 named primary sites (655 malignant, 50 uncertain malignancy) and 13 have non-malignant diagnostic workups. The 705 tumor cases comprise 542 listed solid tumors, 152 hematologic malignancies (71 multiple myeloma, 53 leukemia, 28 lymphoma), 8 tumors outside the 26 named sites, and 3 unknown primaries; leading sites are rectum/rectosigmoid (100), multiple myeloma (71), breast (59), colon, leukemia, and stomach (53 each), cervix (36), and lung (32).

\subsection{Curation, Verification, and Clinician Review Protocol}
\label{sec:supp_curation}
The curation pipeline turns de-identified longitudinal patient records and 3D DICOM scans into dated decision points and verified multiple-choice questions across six ordered stages (summarized below). Every stage is deterministic except two upstream steps (independent structured extraction from free-text clinical notes and protocol-bound adjudication of disputed fields), and both are checked by programmatic quote verification and four rounds of clinician-in-the-loop review. No language model runs after verification, so upstream updates regenerate AlphaCura-DB deterministically.

\begin{table}[!htb]
\centering
\scriptsize
\setlength{\tabcolsep}{4pt}
\renewcommand{\arraystretch}{1.12}
\begin{tabularx}{\columnwidth}{@{}l>{\raggedright\arraybackslash}X@{}}
\toprule
stage & what it does \\
\midrule
1.\ collect \& de-identify & Join each patient's 3D scans and six record modalities; strip identifiers and DICOM headers, translate Russian text to English, and preserve exact relative day intervals (\cref{sec:supp_ethics}). \\
2.\ extract clinical fields & Claude Sonnet~5.5 and Claude Opus~5.5 independently extract closed-schema values, each backed by a verbatim quote from the record (over 30,000 quotes total). \\
3.\ verify \& adjudicate & Deterministically validate every verbatim quote, date, and coded value (90.8\% inter-annotator agreement across 63,523 coded values; \cref{tab:supp_agreement}); adjudicate rule-governed disagreements and leave unresolved values unused. \\
4.\ build decision points & Deterministically create 2,514 dated decision points and 7,341 verified questions across 658 patients and 18 patient-invariant closed option lists, hiding future and target-revealing entries. \\
5.\ clinician review & Five board-certified clinicians audit all questions of the 5\% most disputed patients, fix root causes at the source, and rebuild across four rounds until incorrect ground truth on those records falls below 8\%. \\
6.\ automated audit & Check every generated JSON file for strict temporal cutoffs, hidden paired imaging reports, valid option indices, and separated reference answers. \\
\bottomrule
\end{tabularx}
\end{table}

\nbf{Independent dual-model extraction}
Under a written closed-schema protocol, Claude Sonnet~5.5~\citep{anthropic2026sonnet55} and Claude Opus~5.5~\citep{anthropic2026opus55} read each de-identified record independently~\citep{agrawal2022large} without access to each other's output. Each model extracts structured annotations covering primary diagnosis and TNM stage, dated treatment decisions (922 total, including 881 made by a tumor board), administered treatments, response assessments, complications with prescribed supportive measures, and CT, MRI, and PET imaging report findings. Every coded value must carry a verbatim quote from the record (over 30,000 quotes total). Unstated values remain empty without inference, except deterministic TNM stage grouping when component T, N, and M categories are explicitly recorded.

\nbf{Deterministic verification and adjudication}
Before any question is constructed, a deterministic verification program validates every extracted field on three criteria: its quote appears verbatim in the source record, its date is well-formed and within the patient's timeline, and its value belongs to the closed schema. Annotators reach 90.8\% agreement across 63,523 coded values (\cref{tab:supp_agreement}), exceeding 98\% on malignancy, primary site, histologic type, TNM stage, and core treatment attributes while differing mainly on whether a borderline clinical note marks a separate episode or modification. Where the two models differ on a field needed by a question, a language-model adjudicator~\citep{zheng2023judging} inspects the source record alongside both verbatim quotes under the written protocol; any value that remains ambiguous under the protocol is left unused.

\nbf{Clinician review and iterative rebuild}
Extraction criteria, adjudication rules, and deterministic builder logic were refined with five board-certified clinicians in the loop~\citep{northcutt2021pervasive}: two medical oncologists reviewed clinical-finding and clinical-decision tasks on systemic therapy and supportive care, and three radiologists reviewed scan-interpretation and follow-up imaging tasks. Each round selected the 5\% most disputed patients by inter-annotator disagreement so clinician review focused on the lowest-agreement records. Clinicians audited all generated questions for those patients directly against the complete multimodal record and imaging reports, marking each ground-truth answer correct or logging the error and its root cause (an extraction miss, a protocol edge case, or a builder rule). Every root cause was fixed at its source by updating annotations, refining protocol rules, or updating the builder, and the pipeline was rerun end-to-end before selecting the next round's most disputed patients. Review stopped after four rounds once incorrect ground truth on those 5\% most disputed patients fell below 8\%, defining the 8\% \emph{ground-truth review bound} in Sections~5.2 and~6.2 of the main paper.

\nbf{Deterministic question building and automated checks}
AlphaCura-DB retains all 718 de-identified patient records from hospital intake and creates a benchmark question at each dated decision point where prior clinical entries precede a verified closed-schema finding or decision. This rule yields 2,514 dated decision points and 7,341 verified questions across 658 patients and eight tasks (Figure~1 of the main paper; the remaining 60 intake records have no verified decision-point question; \cref{tab:supp_stats,tab:supp_steps}). Uniform prompts pair with 18 patient-invariant closed option lists (\cref{sec:supp_answer_lists}), assigning ``None of the above'' when no listed option applies at that decision point and ``Cannot be determined from the information given'' when prior evidence up to that date is insufficient. Finally, an automated audit checks every generated JSON file directly to verify that: (i) no entry or scan dated after the decision point enters an input, and same-day entries recording or revealing the target finding or decision are excluded; (ii) paired full-text imaging reports within three days of an image-report pair are excluded from standard image-based inputs (\cref{sec:supp_splits}); (iii) all option lists and ground-truth indices match the closed schema, with reference answers stored separately from benchmark inputs; and (iv) no residual identifiers or unshifted calendar dates appear in released fields.

\subsection{Terminology Hierarchy and Summary Statistics}
\label{sec:supp_statistics}
\Cref{tab:supp_terms} defines the core record and evaluation terms of AlphaCura-DB, \cref{tab:supp_stats} summarizes statistics across the full 718-patient record cohort and the 658 patients contributing verified benchmark questions, and \cref{tab:supp_agreement} reports inter-annotator agreement across coded value groups.

\begin{table}[t]
\centering
\caption{\textbf{Hierarchy of record and task terms in AlphaCura-DB.} Indented terms are contained within the term above them; decision-point inputs link prior record entries and images to benchmark questions.}
\label{tab:supp_terms}
\scriptsize
\setlength{\tabcolsep}{2.5pt}
\begin{tabular*}{\columnwidth}{@{\extracolsep{\fill}}lp{114pt}r@{}}
\toprule
term & definition & count \\
\midrule
\multicolumn{3}{@{}l}{\textit{patient records}} \\
\quad patient & person evaluated for cancer & 718 \\
\quad\; record & time-ordered hospital data of 1 patient & 1 / pt \\
\quad\;\; modality & scans, imaging/pathology reports, labs, medications, procedures & 6 \\
\quad\;\;\; entry & dated item in a modality & 149 med. \\
\quad\;\;\; scan & 3D CT, MRI, or PET DICOM exam & 1,725 \\
\quad\;\; treatment dec. & dated clinical/tumor-board plan & 922 \\
\quad\; image-report pair & scan + same-modality report ($\leq$3 d) & 468 \\
\addlinespace
\multicolumn{3}{@{}l}{\textit{tasks and questions}} \\
\quad task & clinical capability (3 findings, 5 decisions) & 8 \\
\quad\; question type & clinical attribute (19 single, 7 multi) & 26 \\
\quad\; decision point & dated care moment with finding/decision & 2,514 \\
\quad\;\; input & prior entries, images, and questions & 1 / pt.\ day \\
\quad\;\; question & verified multiple-choice question & 7,341 \\
\bottomrule
\end{tabular*}
\end{table}

\begin{table}[t]
\centering
\caption{\textbf{AlphaCura-DB pairs 718 longitudinal patient records (median 149 entries) with 7,341 verified questions across 658 patients.} IQR: interquartile range.}
\label{tab:supp_stats}
\scriptsize
\setlength{\tabcolsep}{2.5pt}
\begin{tabular*}{\columnwidth}{@{\extracolsep{\fill}}lr@{}}
\toprule
statistic & value \\
\midrule
\multicolumn{2}{@{}l}{\textit{patient records}} \\
\quad patients (with tumor / non-malignant) & 718 (705 / 13) \\
\quad patients with all six modalities & 622 (86.6\%) \\
\quad named primary cancer sites & 26 \\
\quad scans: total (CT / MRI / PET) & 1,725 (896 / 762 / 67) \\
\quad patients with $\geq2$ scan dates & 409 \\
\quad imaging / pathology reports & 9,258 / 3,172 \\
\quad laboratory / medication / procedure entries & 99,366 / 22,069 / 14,161 \\
\quad entries per record, median (IQR; max) & 149 (97--266; 1,683) \\
\quad dated treatment decisions (by tumor board) & 922 (881) \\
\quad image-report pairs (CT / MRI / PET) & 468 (227 / 228 / 13) \\
\addlinespace
\multicolumn{2}{@{}l}{\textit{tasks and questions}} \\
\quad decision points (with images) & 2,514 (1,073) \\
\quad decision points per patient, median (IQR; max) & 3 (2--5; 26) \\
\quad multi-day span ($n=517$), median (IQR; max) & 107 d (33--262; 17.5 yr) \\
\quad tasks / question types / closed option lists & 8 / 26 / 18 \\
\quad verified questions (single-choice / multi-select) & 7,341 (5,595 / 1,746) \\
\quad train / val / test patients ($n=658$) & 395 / 129 / 134 \\
\quad train / val / test questions & 4,407 / 1,466 / 1,468 \\
\bottomrule
\end{tabular*}
\end{table}

\begin{table}[t]
\centering
\caption{\textbf{Two independent language-model annotators reach 90.8\% agreement across all 63,523 coded values.} Disagreements arise primarily on event-presence detection rather than attribute coding of identified events.}
\label{tab:supp_agreement}
\scriptsize
\setlength{\tabcolsep}{3.5pt}
\begin{tabular*}{\columnwidth}{@{\extracolsep{\fill}}lrr@{}}
\toprule
value group & values & agreement (\%) \\
\midrule
\textit{diagnosis and staging} & & \\
\quad malignancy, primary site, histologic type & 2,154 & 98.2 \\
\quad T, N, M categories and stage group & 3,056 & 98.3 \\
\textit{administered treatments} & & \\
\quad modality, drugs, and start date & 3,989 & 98.9 \\
\quad treatment episode / modification presence & 1,880 / 258 & 89.6 / 73.1 \\
\textit{treatment decisions} & & \\
\quad decision type / initial strategy & 884 / 547 & 94.8 / 88.5 \\
\quad selected drugs / later action \& reason & 398 / 560 & 88.1 / 80.2 \\
\textit{response \& supportive care} & & \\
\quad tumor change / response presence & 1,137 / 1,664 & 97.4 / 68.3 \\
\quad supportive measures / complication presence & 945 / 1,650 & 84.4 / 81.9 \\
\textit{CT, MRI, and PET imaging report findings} & & \\
\quad regional nodes / primary site & 1,118 / 1,101 & 96.9 / 91.7 \\
\quad metastasis status and sites & 1,420 & 86.3 \\
\midrule
all coded values & 63,523 & 90.8 \\
\bottomrule
\end{tabular*}
\end{table}

\section{Tasks and Evaluation Protocol}
\label{sec:supp_protocol}

\subsection{Tasks and Closed Option Lists}
\label{sec:supp_answer_lists}
\Cref{tab:supp_steps} summarizes question counts by task, and \cref{tab:answer_type_mapping} maps each question type to its closed option list. Every list below is patient-invariant and ends with ``None of the above'' and ``Cannot be determined from the information given.''

\begin{table}[t]
\centering
\caption{\textbf{Of the 7,341 verified questions across eight tasks, 4,624 evaluate clinical findings and 2,717 evaluate clinical decisions.} Official test split: $n=1,468$ (926 findings, 542 decisions).}
\label{tab:supp_steps}
\scriptsize
\setlength{\tabcolsep}{3pt}
\begin{tabular*}{\columnwidth}{@{\extracolsep{\fill}}lrrrr@{}}
\toprule
task & \makecell[br]{question\\types} & \makecell[br]{decision\\points} & questions & \makecell[br]{test\\questions} \\
\midrule
\textit{clinical findings} & 14 & 1,217 & 4,624 & 926 \\
\quad diagnosis and staging & 7 & 630 & 3,609 & 724 \\
\quad scan interpretation & 5 & 284 & 661 & 132 \\
\quad follow-up imaging & 2 & 303 & 354 & 70 \\
\textit{clinical decisions} & 12 & 1,297 & 2,717 & 542 \\
\quad next tests & 1 & 146 & 146 & 29 \\
\quad initial treatment & 4 & 341 & 988 & 198 \\
\quad treatment intent & 1 & 117 & 117 & 23 \\
\quad later treatment & 5 & 260 & 1,033 & 206 \\
\quad supportive care & 1 & 433 & 433 & 86 \\
\midrule
all & 26 & 2,514 & 7,341 & 1,468 \\
\bottomrule
\end{tabular*}
\end{table}

\begin{table}[t]
\centering
\caption{\textbf{Mapping from the 26 question types (19 single-choice [SC] and 7 multi-select [MS]) to the 18 closed option lists.}}
\label{tab:answer_type_mapping}
\scriptsize
\setlength{\tabcolsep}{3pt}
\begin{tabular*}{\columnwidth}{@{\extracolsep{\fill}}lll@{}}
\toprule
task and question type & format & option list \\
\midrule
\multicolumn{3}{@{}l}{\textit{diagnosis and staging}} \\
\quad whether patient has cancer & SC & \texttt{malignant} \\
\quad primary site & SC & \texttt{site} \\
\quad histologic type & SC & \texttt{histology} \\
\quad T / N / M category (3 types) & SC & \texttt{T}, \texttt{N}, \texttt{M} \\
\quad stage group & SC & \texttt{stage\_group} \\
\multicolumn{3}{@{}l}{\textit{scan interpretation}} \\
\quad tumor site & SC & \texttt{site} \\
\quad nodes / invasion / metastasis (3 types) & SC & \texttt{yes\_no} \\
\quad metastatic sites & MS & \texttt{metastasis\_site} \\
\multicolumn{3}{@{}l}{\textit{follow-up imaging}} \\
\quad tumor change & SC & \texttt{change} \\
\quad new lesion & SC & \texttt{yes\_no} \\
\multicolumn{3}{@{}l}{\textit{clinical decisions}} \\
\quad next tests (\textit{next tests}) & MS & \texttt{test\_menu} \\
\quad intent (\textit{initial} \& \textit{treatment intent}; 2) & SC & \texttt{intent} \\
\quad strategy (\textit{initial treatment}) & SC & \texttt{strategy} \\
\quad action (\textit{later treatment}) & SC & \texttt{action} \\
\quad modification (\textit{later treatment}) & SC & \texttt{modification} \\
\quad reason (\textit{later treatment}) & SC & \texttt{reason} \\
\quad drugs (\textit{initial} \& \textit{later treatment}; 2) & MS & \texttt{drug} \\
\quad tests ordered (\textit{initial} \& \textit{later}; 2) & MS & \texttt{test\_menu} \\
\quad supportive measures (\textit{supportive care}) & MS & \texttt{supportive\_measure} \\
\bottomrule
\end{tabular*}
\end{table}

\nbf{Binary, staging, and response lists}
\textbf{\texttt{malignant}} and \textbf{\texttt{yes\_no}}: yes; no. \textbf{\texttt{T}}: T0; Tis; T1 to T4. \textbf{\texttt{N}}: N0 to N3. \textbf{\texttt{M}}: M0; M1. \textbf{\texttt{stage\_group}}: 0; I to IV. \textbf{\texttt{intent}}: curative; palliative; supportive. \textbf{\texttt{change}}: no visible tumor; decreased; unchanged; increased; mixed.

\nbf{Anatomic sites and histology}
\textbf{\texttt{site}}: esophagus; stomach; colon; rectum or rectosigmoid; anus; small intestine; liver; bile duct or gallbladder; pancreas; lung; breast; cervix; uterus; ovary; vulva or vagina; prostate; testis; kidney; bladder or urinary tract; head and neck; thyroid; brain or spinal cord; bone or soft tissue; skin; multiple myeloma; lymphoma; leukemia; unknown primary; no cancer. \textbf{\texttt{metastasis\_site}}: liver; lung; pleura; peritoneum; bone; brain; adrenal gland; distant lymph nodes; ovary; skin or soft tissue. \textbf{\texttt{histology}}: adenocarcinoma; squamous cell carcinoma; neuroendocrine tumor or carcinoma; hepatocellular carcinoma; cholangiocarcinoma; urothelial carcinoma; invasive breast carcinoma; gynecologic carcinoma (serous, endometrioid, other); renal cell carcinoma; sarcoma or GIST; melanoma; germ cell tumor; glioma or other CNS tumor; Hodgkin lymphoma; non-Hodgkin lymphoma; plasma cell myeloma; acute myeloid leukemia; acute lymphoblastic leukemia; chronic leukemia or myeloproliferative neoplasm; other carcinoma; benign or no tumor.

\nbf{Diagnostic tests}
\textbf{\texttt{test\_menu}}: CT chest; CT abdomen or pelvis; CT other region; MRI pelvis; MRI abdomen or liver; MRI brain; MRI other region; PET/CT; ultrasound; mammography or breast imaging; bone scan; upper endoscopy; colonoscopy or rectoscopy; bronchoscopy; cystoscopy or hysteroscopy; biopsy with histology; cytology; immunohistochemistry; molecular or genetic test; tumor markers; bone marrow examination; protein studies; cardiac assessment; diagnostic laparoscopy or other surgical staging.

\nbf{Treatment strategies, actions, and supportive care}
\textbf{\texttt{strategy}}: surgery first; neoadjuvant drug treatment, then surgery; neoadjuvant radiotherapy or chemoradiotherapy, then surgery; definitive radiotherapy or chemoradiotherapy; adjuvant drug treatment; adjuvant radiotherapy or chemoradiotherapy; palliative drug treatment; palliative radiotherapy; local or interventional treatment; induction chemotherapy; consolidation or stem cell transplant; maintenance treatment; observation only; supportive care only; no treatment decision yet, further tests first; drug treatment without a stated purpose. \textbf{\texttt{action}}: continue the same treatment; continue with a modified regimen; switch to a different drug treatment; proceed to surgery; proceed to radiotherapy; start the next planned phase (adjuvant, consolidation, maintenance or transplant); stop treatment and observe; supportive care only. \textbf{\texttt{modification}}: add a drug; drop a drug; reduce the dose; increase the dose; delay the next course; change the schedule or route. \textbf{\texttt{reason}}: planned course completed; response; progression; toxicity or complication; new test result; patient condition or choice. \textbf{\texttt{supportive\_measure}}: antibiotic, antifungal or antiviral treatment; growth factor for low white cells; transfusion of blood components; iron, vitamin or erythropoietin treatment of anemia; anticoagulant or other treatment of thrombosis; pain treatment; treatment of nausea, vomiting or diarrhea; correction of fluids, electrolytes or nutrition; liver-protective or other organ-protective drug; steroid or antihistamine for an allergic or immune reaction; procedure for a complication (drainage, puncture, stent, endoscopy, reoperation); transfer to intensive care.

\nbf{Anticancer drugs}
\textbf{\texttt{drug}}: afatinib; anastrozole; arsenic trioxide; asparaginase; atezolizumab; axitinib; azacitidine; BCG vaccine; bendamustine; bevacizumab; bicalutamide; bleomycin; blinatumomab; bortezomib; brentuximab vedotin; busulfan; calcium folinate (leucovorin); calcium levofolinate (levofolinic acid); capecitabine; carboplatin; cetuximab; cisplatin; cyclophosphamide; cytarabine; dacarbazine; daratumumab; dasatinib; daunorubicin; decitabine; dexamethasone; docetaxel; doxorubicin; durvalumab; enasidenib; epirubicin; etoposide; everolimus; fludarabine; fluorouracil; fulvestrant; gefitinib; gemcitabine; gemtuzumab ozogamicin; gilteritinib; goserelin; hydroxycarbamide (hydroxyurea); ibrutinib; idarubicin; ifosfamide; imatinib; interferon; irinotecan; ixazomib; lapatinib; lenalidomide; letrozole; levonorgestrel; megestrol; melphalan; mercaptopurine; methotrexate; methylprednisolone; midostaurin; mitomycin; mitoxantrone; nilotinib; nivolumab; octreotide; olaparib; osimertinib; oxaliplatin; paclitaxel; palbociclib; panitumumab; pembrolizumab; pemetrexed; pertuzumab; pomalidomide; prednisolone; procarbazine; pucotenlimab; ramucirumab; regorafenib; ribociclib; rituximab; ruxolitinib; sacituzumab govitecan; sintilimab; sorafenib; tamoxifen; teclistamab; tegafur; tegafur, combinations (tegafur, gimeracil and oteracil: S-1); temozolomide; thalidomide; toremifene; trastuzumab; trastuzumab deruxtecan; trastuzumab emtansine; treosulfan; tretinoin; triptorelin; venetoclax; vinblastine; vincristine; vinorelbine.

\subsection{Patient Splits and Decision-Point Inputs}
\label{sec:supp_splits}
The 658 patients with verified questions are partitioned into patient-disjoint, task-balanced training (395 patients; 1,510 decision points; 4,407 questions), validation (129; 502; 1,466), and official test (134; 502; 1,468) splits.

\nbf{Temporal filtering and paired input versions}
Each decision-point input retains only entries and scans dated on or before that day and hides same-day entries recording or revealing the target finding or decision; standalone scan interpretation provides only the sampled images of one scan plus a minimal header (sex, age, modality, date, body region). Matching 468 scans (227 CT, 228 MRI, 13 PET) to same-modality imaging reports within three days defines three paired input versions: (i) \emph{with images} (standard open-loop input, hiding paired imaging reports), (ii) \emph{with imaging reports in their place} ($n=419$ paired test questions across 153 decision points from 60 patients), and (iii) \emph{with neither} (the text-only record version omitting both the images and their paired imaging reports). Open-loop evaluation uses ground-truth earlier answers and clinician-chosen test results (\cref{sec:supp_sequential} details closed-loop runs); paired open-loop modality ablations remove images ($n=597$), the two most recent laboratory dates ($n=534$), or linked pathology reports ($n=212$).

\subsection{Model Interfaces and Image Preparation}
\label{sec:supp_decoding}
Models receive an identical text prompt and output a JSON map from question IDs to selected option indices. Open-weight zero-shot runs use greedy decoding with a 2,048-token cap (4,096 with thinking for HuatuoGPT-3-27B). Five models (InternVL3.5-8B-Flash, Lingshu-I-8B, MedGemma-1.5-4B, MedGemma-27B, and HuatuoGPT-3-27B after thinking) enforce JSON-schema constrained decoding over valid option indices; the other four generate JSON directly, and GPT-5.5~\citep{openai2026gpt55} (\texttt{gpt-5.5-2026-04-24} / \texttt{2026-04-23}) uses reasoning effort none, low verbosity, a 2,048-token cap, and $4\times4$ tiled $1024\times1024$ images ($\leq 256\times240$ pixels/cell).

\nbf{Image preparation}
Each input allocates at least one slice per eligible CT, MRI, or PET volume and distributes remaining slots round-robin up to 85 images per input and 32 slices per 3D volume, sampled deterministically at evenly spaced bin centers in right-anterior-superior orientation without spatial interpolation. CT uses soft-tissue ($[-160,240]$ HU), lung ($[-1350,150]$ HU), and bone ($[-500,1300]$ HU) RGB windows; MRI and PET scale linearly between the 0.5th and 99.5th frame intensity percentiles. Slices resize bilinearly to $448\times448$ pixels with aspect-preserving black padding; inputs exceeding 32,768 tokens uniformly subsample images while retaining all volumes and full text.

\subsection{Independent Clinician Reader Study}
\label{sec:supp_reader}
An independent board-certified clinician evaluated 129 questions across 18 test patients (block~1 of the official test set) from the exact model inputs without institutional context or live tumor-board discussion. In Table~1 of the main paper and \cref{tab:supp_sft_tasks}, ``tests ordered'' and initial-treatment ``intent'' questions are grouped under \emph{next tests} and \emph{treatment intent} so each clinician question counts once under its clinical content, whereas full-test model rows retain standard task assignments (\cref{tab:supp_steps}). Like zero-shot models, the clinician scores significantly higher on clinical findings (44.4\%) than on clinical decisions (14.0\%; 31.0\% overall, \cref{tab:supp_sft_tasks,tab:supp_group_cis}); on the same 129-question subset, the baseline reaches 49.6\%, GPT-5.5 51.2\%, open-weight zero-shot models 27.9\%--62.8\%, and AlphaCura-4B and AlphaCura-8B 64.3\% and 58.1\%.

\subsection{Scoring and Uncertainty}
\label{sec:supp_scoring}
\emph{Accuracy} (\%) requires exact option-set match, counting unreadable or empty outputs as errors. All 95\% CIs use a 10,000-resample patient-level percentile bootstrap~\citep{efron1993introduction}, computing paired differences on matched patient resamples before rounding~\citep{lubonja2025auditing}. Throughout this supplementary material, statistical significance is evaluated with two-sided patient-level $t$-tests (paired $t$-tests~\citep{student1908probable} for paired comparisons and Welch's $t$-tests~\citep{welch1947generalization} across models), with $p<0.05$ considered statistically significant. The patient-blind \emph{most-frequent-answer baseline} predicts the modal training answer of each question type ($n=4,407$ questions across 395 patients; lexicographic tie-break). We additionally report two class- and option-balanced metrics:
\begin{itemize}[leftmargin=*,nosep,itemsep=1.5pt]
    \item \textbf{Single-choice balanced accuracy} (\%): Unweighted mean recall across all 116 observed question-type/option classes on the 1,123 single-choice test questions ($\geq$10 test questions per class in \cref{sec:supp_secondary}).
    \item \textbf{Multi-select F1} (\%): Unweighted mean binary F1, $2\,\mathrm{TP}/(2\,\mathrm{TP}+\mathrm{FP}+\mathrm{FN})$, across all 101 observed question-type/option pairs on the 345 multi-select test questions.
\end{itemize}

\section{Extended AlphaCura Fine-Tuning}
\label{sec:supp_alphacura}

Section~5 of the main paper introduces AlphaCura through two lightweight models, AlphaCura-4B and AlphaCura-8B. Here we present all nine AlphaCura models across the open-weight vision-language models, report task accuracy in \cref{tab:supp_sft_tasks} and paired changes across five summary metrics in \cref{fig:supp_alphacura_performance}, compare separate-image and $4\times4$ tiled-image training (\cref{fig:supp_separate_images}), and evaluate external transfer on MTBBench~\citep{vasilev2025mtbbench} and Gastric-X~\citep{li2026gastricx} (\cref{fig:supp_external_transfer}).

\subsection{The AlphaCura Model Set}
\label{sec:supp_alphacura_models}
AlphaCura is the set of vision-language models fine-tuned on the training split of AlphaCura-DB without modifying the underlying pretrained weights. Any vision-language model fine-tuned on AlphaCura-DB belongs to AlphaCura. Table~1 and Section~5 of the main paper report two lightweight instantiations, AlphaCura-4B (fine-tuned MedGemma-1.5-4B~\citep{sellergren2026medgemma}, 61.6\% overall accuracy) and AlphaCura-8B (fine-tuned InternVL3.5-8B-Flash~\citep{wang2025internvl35}, 61.9\%, also shown in Figure~1 of the main paper), which surpass every zero-shot model up to 31B parameters and GPT-5.5 in overall accuracy (paired difference $+3.2$ points, 95\% CI $+0.3$, $+5.9$, a statistically significant gain for AlphaCura-8B over zero-shot HuatuoGPT-3-27B). For this supplementary material, we apply the same fine-tuning procedure to the remaining seven open-weight models from Table~1 of the main paper: three general-purpose models (Qwen3.8-27B~\citep{qwen2026qwen38checkpoint}, Gemma-4-31B~\citep{gemmateam2026gemma4}, and Gemma-3-27B~\citep{gemmateam2025gemma3}) and four medical models (HuatuoGPT-3-27B~\citep{chen2026huatuogpt3,freedom2026huatuogpt3}, HealthGPT-Pro-27B~\citep{lin2025healthgpt,lintw2026healthgptpro}, MedGemma-27B~\citep{sellergren2025medgemma}, and Lingshu-I-8B~\citep{lasateam2025lingshu,lingshu2026lingshui8b}). Keeping the short names AlphaCura-4B and AlphaCura-8B for the two main-paper models, we name the seven additional models AlphaCura-Qwen-27B, AlphaCura-31B, AlphaCura-Gemma-27B, AlphaCura-Huatuo-27B, AlphaCura-HealthGPT-27B, AlphaCura-MedGemma-27B, and AlphaCura-Lingshu-8B, reaching 62.3\%--70.7\% overall accuracy on the official test set, significantly exceeding GPT-5.5 and the baseline (\cref{tab:supp_sft_tasks}). GPT-5.5 remains a closed-source zero-shot comparator.

\begin{table*}[t]
\centering
\caption{\textbf{All nine AlphaCura models exceed the best zero-shot model (58.7\%), and AlphaCura-Qwen-27B leads at 70.7\% overall accuracy.} This table adds the seven other AlphaCura models to Table~1 of the main paper: accuracy (\%) and 95\% CIs by task and overall on the official test set (1,468 questions). Each AlphaCura model is shaded and listed last in the group of its base model. The nine models reach 68.6\%--82.6\% on supportive care, where zero-shot models reach at most 24.4\%. $^*$Statistically significant gain over its base model. Bold marks the highest accuracy in each column.}
\label{tab:supp_sft_tasks}
\scriptsize
\setlength{\tabcolsep}{1.5pt}
\begin{threeparttable}
\begin{tabular*}{\textwidth}{@{\hspace{\tabcolsep}\extracolsep{\fill}}lccccccccc}
\toprule
 & \multicolumn{3}{c}{clinical findings} & \multicolumn{5}{c}{clinical decisions} & \\
\cmidrule(lr){2-4}\cmidrule(lr){5-9}
model & \makecell[b]{diagnosis\\and staging} & \makecell[b]{scan\\interpretation} & \makecell[b]{follow-up\\imaging} & \makecell[b]{next\\tests} & \makecell[b]{initial\\treatment} & \makecell[b]{treatment\\intent} & \makecell[b]{later\\treatment} & \makecell[b]{supportive\\care} & overall \\
\midrule
most frequent answer & 39.4{\tiny\,(36.0, 42.6)} & \textbf{49.2}{\tiny\,(39.9, 58.7)} & 28.6{\tiny\,(20.3, 38.3)} & \textbf{17.2}{\tiny\,(4.5, 31.0)} & 54.0{\tiny\,(47.1, 61.1)} & 95.7{\tiny\,(85.7, 100.0)} & 64.6{\tiny\,(59.7, 69.9)} & 59.3{\tiny\,(47.4, 69.1)} & 46.9{\tiny\,(44.6, 49.0)} \\
clinician$^\ddagger$ & 41.7{\tiny\,(31.1, 55.6)} & 33.3{\tiny\,(0.0, 50.0)} & 83.3{\tiny\,(38.2, 100.0)} & 0.0{\tiny\,(0.0, 0.0)} & 20.0{\tiny\,(0.0, 90.6)} & 25.0{\tiny\,(0.0, 50.0)} & 22.7{\tiny\,(9.1, 30.0)} & 0.0{\tiny\,(0.0, 0.0)} & 31.0{\tiny\,(25.9, 39.6)} \\
\midrule
\multicolumn{10}{@{}l}{\textit{general-purpose closed-source models}} \\
\quad GPT-5.5{\tiny\citep{openai2026gpt55}} & 68.4{\tiny\,(63.6, 73.3)} & 23.5{\tiny\,(14.8, 32.8)} & 90.0{\tiny\,(83.3, 96.4)} & 6.9{\tiny\,(0.0, 18.5)} & 25.3{\tiny\,(18.3, 32.5)} & 95.7{\tiny\,(85.7, 100.0)} & 29.6{\tiny\,(19.2, 42.4)} & 17.4{\tiny\,(9.9, 26.2)} & 50.3{\tiny\,(47.3, 53.6)} \\
\addlinespace
\multicolumn{10}{@{}l}{\textit{general-purpose open-weight models}} \\
\quad Qwen3.8-27B{\tiny\citep{qwen2026qwen38checkpoint}} & 67.4{\tiny\,(62.6, 72.3)} & 38.6{\tiny\,(28.7, 48.1)} & 60.0{\tiny\,(48.0, 71.2)} & 0.0{\tiny\,(0.0, 0.0)} & 37.4{\tiny\,(29.4, 45.3)} & 95.7{\tiny\,(85.7, 100.0)} & 18.0{\tiny\,(9.0, 29.9)} & 7.0{\tiny\,(2.3, 12.7)} & 49.0{\tiny\,(45.3, 52.9)} \\
\quad Gemma-4-31B{\tiny\citep{gemmateam2026gemma4}} & 69.3{\tiny\,(64.3, 74.5)} & 18.9{\tiny\,(11.6, 26.2)} & 87.1{\tiny\,(78.7, 94.1)} & 3.4{\tiny\,(0.0, 12.0)} & 14.6{\tiny\,(8.2, 21.6)} & 95.7{\tiny\,(85.7, 100.0)} & 30.6{\tiny\,(21.6, 40.5)} & 14.0{\tiny\,(7.1, 22.1)} & 48.7{\tiny\,(45.5, 52.1)} \\
\quad InternVL3.5-8B-Flash{\tiny\citep{wang2025internvl35}} & 58.0{\tiny\,(54.3, 61.8)} & 28.0{\tiny\,(18.5, 37.9)} & 78.6{\tiny\,(64.7, 88.6)} & 0.0{\tiny\,(0.0, 0.0)} & 32.3{\tiny\,(26.2, 38.5)} & 91.3{\tiny\,(78.6, 100.0)} & 46.6{\tiny\,(39.5, 55.3)} & 3.5{\tiny\,(0.0, 7.8)} & 47.4{\tiny\,(44.9, 50.1)} \\
\quad Gemma-3-27B{\tiny\citep{gemmateam2025gemma3}} & 57.3{\tiny\,(53.2, 61.5)} & 12.1{\tiny\,(6.1, 19.1)} & 88.6{\tiny\,(80.9, 94.7)} & 0.0{\tiny\,(0.0, 0.0)} & 16.2{\tiny\,(10.4, 22.6)} & 87.0{\tiny\,(71.4, 100.0)} & 16.0{\tiny\,(11.2, 21.5)} & 8.1{\tiny\,(2.8, 14.3)} & 39.9{\tiny\,(36.9, 42.9)} \\
\ocbshaderow\quad AlphaCura-Qwen-27B & 78.2$^*${\tiny\,(73.7, 82.5)} & 43.2$^*${\tiny\,(33.3, 52.9)} & 91.4{\tiny\,(82.8, 98.1)} & 13.8{\tiny\,(2.9, 27.3)} & \textbf{60.6}$^*${\tiny\,(54.3, 67.0)} & \textbf{100.0}{\tiny\,(100.0, 100.0)} & 64.6$^*${\tiny\,(57.5, 72.9)} & \textbf{82.6}$^*${\tiny\,(75.0, 89.6)} & \textbf{70.7}$^*${\tiny\,(67.6, 73.8)} \\
\ocbshaderow\quad AlphaCura-31B & 72.9{\tiny\,(67.5, 78.2)} & 40.2$^*${\tiny\,(29.5, 50.7)} & \textbf{92.9}$^*${\tiny\,(84.8, 98.7)} & 10.3{\tiny\,(0.0, 23.1)} & 57.6$^*${\tiny\,(50.8, 64.6)} & \textbf{100.0}{\tiny\,(100.0, 100.0)} & \textbf{68.0}$^*${\tiny\,(61.4, 75.7)} & 80.2$^*${\tiny\,(73.3, 86.2)} & 67.8$^*${\tiny\,(64.3, 71.1)} \\
\ocbshaderow\quad AlphaCura-8B & 64.6$^*${\tiny\,(60.7, 68.6)} & 43.9$^*${\tiny\,(35.5, 51.6)} & 85.7{\tiny\,(74.6, 94.0)} & 6.9{\tiny\,(0.0, 18.2)} & 49.0$^*${\tiny\,(43.2, 54.9)} & \textbf{100.0}{\tiny\,(100.0, 100.0)} & 63.6$^*${\tiny\,(58.5, 69.3)} & 80.2$^*${\tiny\,(73.1, 87.1)} & 61.9$^*${\tiny\,(59.2, 64.4)} \\
\ocbshaderow\quad AlphaCura-Gemma-27B & 73.5$^*${\tiny\,(68.7, 78.1)} & 43.9$^*${\tiny\,(34.3, 52.6)} & 85.7{\tiny\,(75.0, 93.6)} & 10.3{\tiny\,(0.0, 23.1)} & 55.1$^*${\tiny\,(49.0, 60.9)} & \textbf{100.0}{\tiny\,(100.0, 100.0)} & 67.5$^*${\tiny\,(61.3, 74.5)} & 81.4$^*${\tiny\,(73.5, 88.8)} & 67.7$^*${\tiny\,(64.6, 70.8)} \\
\addlinespace
\multicolumn{10}{@{}l}{\textit{medical open-weight models}} \\
\quad HuatuoGPT-3-27B{\tiny\citep{chen2026huatuogpt3,freedom2026huatuogpt3}} & 78.0{\tiny\,(73.9, 82.2)} & 31.1{\tiny\,(21.6, 41.2)} & 91.4{\tiny\,(83.6, 97.3)} & 0.0{\tiny\,(0.0, 0.0)} & 27.8{\tiny\,(22.3, 33.0)} & 95.7{\tiny\,(85.7, 100.0)} & 45.1{\tiny\,(37.6, 54.3)} & 24.4{\tiny\,(16.7, 32.5)} & 58.7{\tiny\,(55.8, 61.6)} \\
\quad HealthGPT-Pro-27B{\tiny\citep{lin2025healthgpt,lintw2026healthgptpro}} & 59.9{\tiny\,(55.9, 64.2)} & 28.8{\tiny\,(20.9, 37.3)} & 91.4{\tiny\,(84.8, 96.8)} & 0.0{\tiny\,(0.0, 0.0)} & 48.5{\tiny\,(41.0, 56.0)} & 30.4{\tiny\,(12.5, 50.0)} & 54.4{\tiny\,(46.4, 62.9)} & 14.0{\tiny\,(7.1, 20.6)} & 52.0{\tiny\,(49.1, 54.9)} \\
\quad MedGemma-27B{\tiny\citep{sellergren2025medgemma}} & 56.5{\tiny\,(52.2, 61.0)} & 31.8{\tiny\,(22.2, 41.2)} & 70.0{\tiny\,(61.9, 80.9)} & 0.0{\tiny\,(0.0, 0.0)} & 15.2{\tiny\,(10.2, 20.9)} & 95.7{\tiny\,(85.7, 100.0)} & 34.0{\tiny\,(26.3, 43.0)} & 12.8{\tiny\,(6.9, 19.4)} & 43.1{\tiny\,(39.9, 46.6)} \\
\quad Lingshu-I-8B{\tiny\citep{lasateam2025lingshu,lingshu2026lingshui8b}} & 55.7{\tiny\,(51.9, 59.4)} & 39.4{\tiny\,(31.0, 47.0)} & 81.4{\tiny\,(67.9, 91.3)} & 0.0{\tiny\,(0.0, 0.0)} & 10.1{\tiny\,(6.6, 13.9)} & 91.3{\tiny\,(77.8, 100.0)} & 34.0{\tiny\,(28.8, 39.0)} & 7.0{\tiny\,(1.6, 13.5)} & 42.8{\tiny\,(40.3, 45.4)} \\
\quad MedGemma-1.5-4B{\tiny\citep{sellergren2026medgemma}} & 51.7{\tiny\,(48.0, 55.5)} & 22.0{\tiny\,(15.0, 29.2)} & 60.0{\tiny\,(45.8, 71.4)} & 0.0{\tiny\,(0.0, 0.0)} & 18.2{\tiny\,(11.5, 25.3)} & 69.6{\tiny\,(50.0, 88.2)} & 15.0{\tiny\,(10.6, 20.1)} & 8.1{\tiny\,(3.1, 13.4)} & 36.4{\tiny\,(33.8, 39.2)} \\
\ocbshaderow\quad AlphaCura-Huatuo-27B & \textbf{79.3}$^*${\tiny\,(75.0, 83.3)} & 35.6{\tiny\,(26.5, 45.3)} & \textbf{92.9}{\tiny\,(85.4, 98.2)} & 6.9{\tiny\,(0.0, 17.4)} & 43.4$^*${\tiny\,(35.5, 51.3)} & \textbf{100.0}{\tiny\,(100.0, 100.0)} & 63.1$^*${\tiny\,(55.2, 71.8)} & 68.6$^*${\tiny\,(57.8, 77.8)} & 67.2$^*${\tiny\,(63.7, 70.6)} \\
\ocbshaderow\quad AlphaCura-HealthGPT-27B & 76.0$^*${\tiny\,(71.3, 80.4)} & 46.2{\tiny\,(36.7, 55.9)} & \textbf{92.9}{\tiny\,(84.5, 98.7)} & \textbf{17.2}$^*${\tiny\,(4.5, 32.0)} & 60.1$^*${\tiny\,(54.3, 66.1)} & \textbf{100.0}{\tiny\,(100.0, 100.0)} & 65.0$^*${\tiny\,(58.5, 72.6)} & \textbf{82.6}$^*${\tiny\,(75.4, 89.4)} & 70.0$^*${\tiny\,(67.1, 73.0)} \\
\ocbshaderow\quad AlphaCura-MedGemma-27B & 72.1$^*${\tiny\,(67.0, 77.1)} & 35.6{\tiny\,(25.7, 45.6)} & 90.0$^*${\tiny\,(82.4, 96.4)} & 3.4{\tiny\,(0.0, 11.1)} & 50.5$^*${\tiny\,(44.0, 57.0)} & 95.7{\tiny\,(85.7, 100.0)} & 66.0$^*${\tiny\,(60.4, 72.5)} & \textbf{82.6}$^*${\tiny\,(75.0, 89.6)} & 65.5$^*${\tiny\,(62.0, 69.1)} \\
\ocbshaderow\quad AlphaCura-Lingshu-8B & 67.5$^*${\tiny\,(62.9, 72.0)} & 36.4{\tiny\,(27.1, 46.1)} & 85.7{\tiny\,(72.0, 95.3)} & \textbf{17.2}$^*${\tiny\,(3.0, 35.3)} & 46.5$^*${\tiny\,(41.3, 51.5)} & \textbf{100.0}{\tiny\,(100.0, 100.0)} & 62.1$^*${\tiny\,(57.0, 67.9)} & 80.2$^*${\tiny\,(72.2, 87.5)} & 62.3$^*${\tiny\,(59.0, 65.6)} \\
\ocbshaderow\quad AlphaCura-4B & 66.7$^*${\tiny\,(61.4, 71.8)} & 31.8$^*${\tiny\,(23.1, 41.2)} & 81.4$^*${\tiny\,(70.0, 90.3)} & 0.0{\tiny\,(0.0, 0.0)} & 52.0$^*${\tiny\,(44.8, 59.6)} & \textbf{100.0}$^*${\tiny\,(100.0, 100.0)} & 63.1$^*${\tiny\,(57.8, 69.3)} & 77.9$^*${\tiny\,(67.9, 86.4)} & 61.6$^*${\tiny\,(58.2, 65.1)} \\
\bottomrule
\end{tabular*}
\begin{tablenotes}[flushleft]
\scriptsize
\item[$\ddagger$] An independent board-certified clinician answered 129 questions from 18 test patients. Each question counts in the task column that matches its content.
\end{tablenotes}
\end{threeparttable}
\end{table*}

\subsection{Training and Evaluation Protocol}
\label{sec:supp_alphacura_protocol}
All nine open-weight AlphaCura models are trained on the same 1,510 decision-point inputs (4,407 verified questions from 395 training patients, of which 651 inputs include images), preserving all dated text records, laboratory results, and pathology reports. To bound visual-token memory across multi-scan records, all sampled images of an input are arranged in temporal and slice order into $4\times4$ \emph{tiled images} of $1024\times1024$ pixels (up to 16 images per tiled image and at most six tiled images per input). Each model trains language-model LoRA adapters~\citep{hu2022lora} (rank 16, alpha 32, dropout 0.05) in BF16 precision with learning rate $2\times10^{-5}$, effective batch size 8, and one epoch (189 optimizer steps), keeping pretrained language weights and vision encoders frozen and computing cross-entropy loss on assistant answer tokens only. Across 502 validation inputs (1,466 questions from 129 validation patients), the one-epoch checkpoint (step~189) is selected; official test patients are excluded from training and checkpoint selection. Before and after fine-tuning, each model is evaluated on the 502 decision-point inputs (1,468 questions) of the 134 official test patients using identical $4\times4$ tiled images and the greedy and constrained decoding protocol described in \cref{sec:supp_decoding}.

\subsection{Paired Test Results Across All Nine AlphaCura Models}
\label{sec:supp_alphacura_results}
\begin{figure*}[t]
\centering
\includegraphics[width=\textwidth]{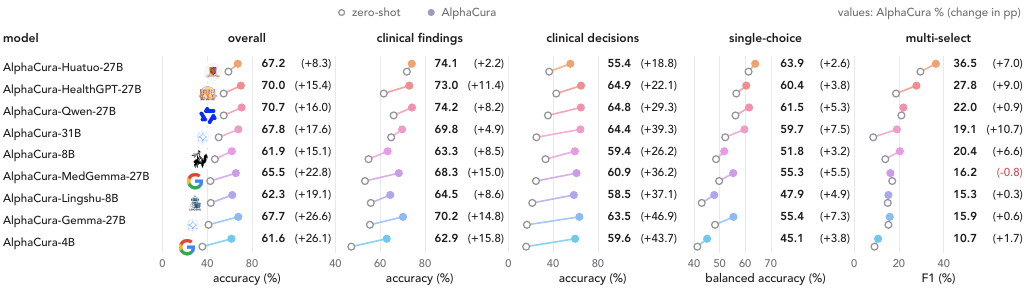}
\caption{\textbf{Fine-tuning on AlphaCura-DB improves clinical-decision accuracy by 18.8--46.9 points across all nine open-weight models.} Hollow and filled points compare paired zero-shot and AlphaCura models under identical $4\times4$ tiled images on 1,468 questions from 134 test patients. Panels show overall accuracy, accuracy on clinical findings ($n=926$) and clinical decisions ($n=542$), single-choice balanced accuracy ($n=1,123$), and multi-select F1 ($n=345$). Bold values give AlphaCura accuracy or score (\%); parentheses give paired percentage-point changes computed before rounding, with decreases in red. Lines connect paired models, and logos identify the base models or their affiliations.}
\label{fig:supp_alphacura_performance}
\end{figure*}

\Cref{fig:supp_alphacura_performance} compares each zero-shot model and its fine-tuned AlphaCura model on identical $4\times4$ tiled images across all 1,468 test questions, reporting paired values and changes in overall accuracy, accuracy on clinical findings and clinical decisions, single-choice balanced accuracy, and multi-select F1. Table~1 of the main paper lists standard separate-image zero-shot accuracies of 36.4\% and 47.4\% alongside tiled-image AlphaCura-4B at 61.6\% and AlphaCura-8B at 61.9\%, whereas holding tiled images fixed gives zero-shot accuracies of 35.6\% and 46.8\% (with best zero-shot tiled accuracies of 58.9\% overall for HuatuoGPT-3-27B and 42.8\% on clinical decisions for HealthGPT-Pro-27B) and statistically significant paired gains of $+26.1$ and $+15.1$ points.

Across all nine open-weight models, AlphaCura fine-tuning significantly raises overall accuracy by $+8.3$ to $+26.6$ percentage points (all nine 95\% CIs exclude zero) and reduces unreadable outputs to zero across all nine models. Lightweight AlphaCura-4B and AlphaCura-8B reach 61.6\% and 61.9\%, and the seven other models reach 62.3\% (AlphaCura-Lingshu-8B), 65.5\% (AlphaCura-MedGemma-27B), 67.2\% (AlphaCura-Huatuo-27B), 67.7\% (AlphaCura-Gemma-27B), 67.8\% (AlphaCura-31B), 70.0\% (AlphaCura-HealthGPT-27B), and 70.7\% (AlphaCura-Qwen-27B; \cref{fig:supp_alphacura_performance}). Gains concentrate on \emph{clinical decisions} (significantly improving all nine models by $+18.8$ to $+46.9$ points overall, including $+46.5$ to $+76.7$ points on supportive care, $+15.0$ to $+51.0$ points on later treatment, and $+13.6$ to $+40.4$ points on initial treatment), while significantly improving overall single-choice balanced accuracy across all nine models ($+2.6$ to $+7.5$ points) and raising multi-select F1 on eight of nine models (up to 36.5\% for AlphaCura-Huatuo-27B and 27.8\% for AlphaCura-HealthGPT-27B, with gains up to $+10.7$ points for AlphaCura-31B and $+6.6$ points for AlphaCura-8B). Within the 321 clinical-decision test questions whose ground truth is a listed clinical option (36.4\% baseline and at most 33.3\% zero-shot), AlphaCura-4B and AlphaCura-8B reach 38.9\% and 44.9\% and larger AlphaCura models reach up to 52.6\%.

\subsection{Separate-Image vs.\ Tiled-Image Control}
\label{sec:supp_alphacura_controls}
\begin{figure}[t]
\centering
\includegraphics[width=\columnwidth]{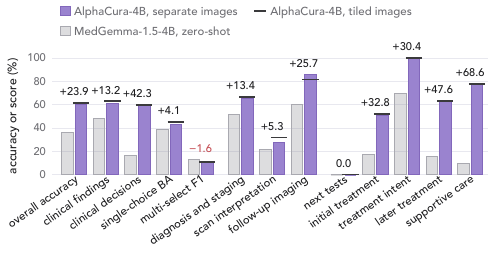}
\caption{\textbf{Image tiling neither drives nor limits AlphaCura's gains: AlphaCura\mbox{-}4B reaches 60.4\% overall accuracy with separate images and 61.6\% with tiled images.} Gray bars: zero-shot MedGemma-1.5-4B. Purple bars: AlphaCura\mbox{-}4B trained and tested with up to 85 separate $448\times448$ images. Dark lines: AlphaCura\mbox{-}4B with $4\times4$ tiled images, at most 4.5 points from the purple bars on all 13 pairs. Numbers show percentage-point changes over zero-shot on the official test set ($n=1{,}468$).}
\label{fig:supp_separate_images}
\end{figure}

To test sensitivity to $4\times4$ image tiling (Section~5.2 of the main paper), we fine-tune MedGemma-1.5-4B under the same one-epoch LoRA procedure while passing up to 85 separate $448\times448$ images per input at both training and test time (\cref{fig:supp_separate_images}). Overall accuracy rises significantly from 36.5\% to 60.4\% ($+23.9$ points; 95\% CI 20.3, 27.4) and clinical-decision accuracy from 16.8\% to 59.0\% ($+42.3$ points), matching tiled-image AlphaCura-4B ($+26.1$ and $+43.7$ points in \cref{fig:supp_alphacura_performance}). Zero-shot overall accuracy also differs by less than one point between separate and tiled images: 36.4\% vs.\ 35.6\% on MedGemma-1.5-4B and 47.4\% vs.\ 46.8\% on InternVL3.5-8B-Flash (\cref{tab:supp_sft_tasks,fig:supp_alphacura_performance}).

\subsection{External Transfer on MTBBench and Gastric-X}
\label{sec:supp_alphacura_external}
\begin{figure}[t]
\centering
\includegraphics[width=\columnwidth]{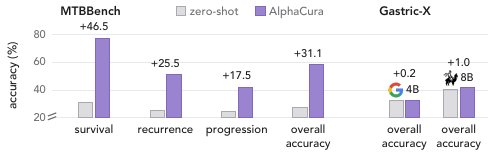}
\caption{\textbf{AlphaCura-4B raises accuracy from 27.3\% to 58.5\% on external MTBBench records, whereas Gastric-X accuracy rises by up to 1.0 point.} Gray bars: zero-shot models; logos name the base models on Gastric-X. Purple bars: AlphaCura models without external fine-tuning (4B and 8B on Gastric-X), on 183 MTBBench questions from 40 patients and on 401 Gastric-X questions from 80 unseen patients. Numbers show percentage-point changes; the axis starts at 20\%.}
\label{fig:supp_external_transfer}
\end{figure}

We evaluate lightweight AlphaCura models without external fine-tuning on longitudinal oncology records in MTBBench~\citep{vasilev2025mtbbench} and preoperative CT-and-laboratory cases in Gastric-X~\citep{li2026gastricx} (\cref{fig:supp_external_transfer}).

\nbf{Longitudinal clinical generalization on MTBBench}
On the external MTBBench cohort (183 questions across 40 MSK-CHORD patients evaluated without domain tools; \cref{fig:supp_external_transfer}), AlphaCura-4B significantly raises overall accuracy over zero-shot MedGemma-1.5-4B from 27.3\% to 58.5\% ($+31.1$ points; 95\% CI $+18.8$, $+42.7$), choice-letter balanced accuracy from 27.6\% to 54.6\% ($+27.1$ points), and macro-F1 from 34.4\% to 50.6\% ($+16.2$ points), reducing unreadable outputs from 70 to 0. Accuracy increases across survival ($31.0\%\rightarrow 77.5\%$, $+46.5$ points), recurrence ($25.5\%\rightarrow 50.9\%$, $+25.5$ points), and progression ($24.6\%\rightarrow 42.1\%$, $+17.5$ points).

\nbf{Preoperative CT and laboratory transfer on Gastric-X}
Gastric-X provides 15--20 preoperative CT images and 16 laboratory results per question without longitudinal clinical notes, and labels T4a and T4b substages separately while AlphaCura-DB trains on parent T0 to T4 categories (\cref{sec:supp_answer_lists}) with frozen vision encoders (Section~5.2 of the main paper). Grouping T4a and T4b under parent T4 across 80 unseen Gastric-X patients (401 questions; \cref{fig:supp_external_transfer}) significantly raises accuracy from 40.6\% to 41.6\% ($+1.0$ point; 95\% CI $+0.2$, $+2.0$) for AlphaCura-8B and from 32.2\% to 32.4\% ($+0.2$ points) for AlphaCura-4B, with 24 gastric-cancer patients in the AlphaCura-DB training split.

\FloatBarrier
\section{Extended Benchmark Results and Controls}
\label{sec:supp_results}

\begin{figure*}[t]
\centering
\includegraphics[width=\textwidth]{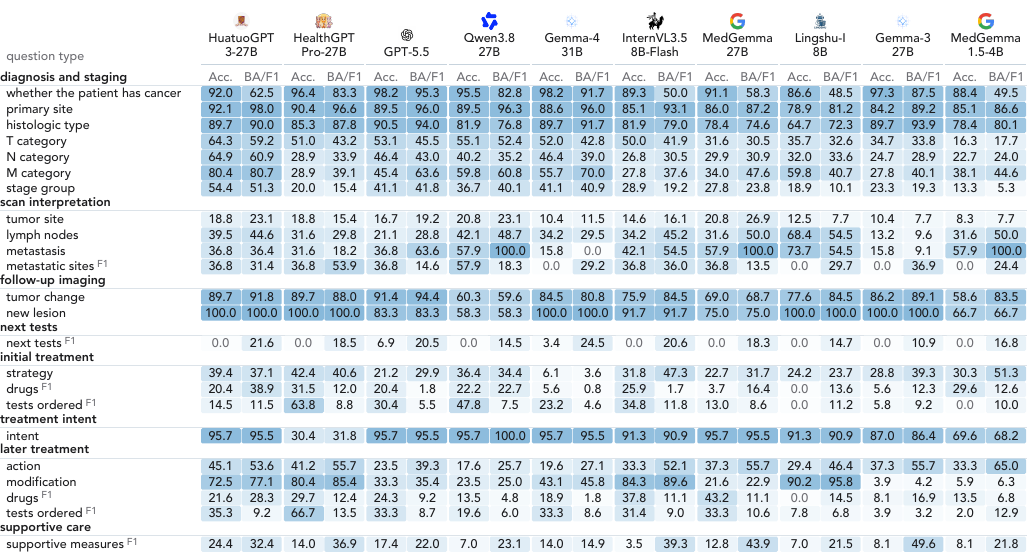}
\caption{\textbf{Zero-shot models identify primary sites and histologic types more accurately than T and N categories or anticancer drugs.} Paired columns compare ten zero-shot models across 23 question types. Acc.: exact-match accuracy. BA: balanced accuracy, averaging recall over classes with at least 10 test questions. F1: the harmonic mean of precision and recall, computed separately for each option with at least one ground-truth selection and averaged within each multi-select question type. Superscript F1 marks multi-select rows; the remaining BA/F1 entries report BA. All values are percentages, with darker blue indicating larger values on a shared 0--100\% scale. Invasion of neighboring organ, initial treatment intent, and later-treatment reason are not shown because no class meets the $n\geq 10$ threshold (on standalone scan metastasis, $n=19$, a single class meets the threshold).}
\label{fig:supp_question_type_results}
\end{figure*}

This section supports Section~6 of the main paper with accuracy and 95\% confidence intervals on clinical findings and clinical decisions (\cref{tab:supp_group_cis}), overall accuracy and additional metrics (\cref{fig:supp_input_changes}), 10-model per-question-type breakdowns (\cref{fig:supp_question_type_results}), paired modality ablations, closed-loop evaluations, shortcut controls, and imaging-report substitutions (\cref{fig:supp_reports_by_task}).

\begin{table}[t]
\centering
\caption{\textbf{Zero-shot models beat the baseline on clinical findings (48.1\%--72.4\% vs.\ 40.0\%) but fall below it on clinical decisions (16.6\%--41.9\% vs.\ 58.7\%), whereas all nine AlphaCura models reach 55.4\%--64.9\%.} We report accuracy (\%) and 95\% CIs on 926 questions on clinical findings and 542 on clinical decisions. Each AlphaCura model is shaded and listed last in the group of its base model. $^*$Statistically significant gain over its base model. Bold marks the highest accuracy in each column.}
\label{tab:supp_group_cis}
\scriptsize
\begin{threeparttable}
\begin{tabular*}{\columnwidth}{@{\hspace{\tabcolsep}\extracolsep{\fill}}lcc}
\toprule
model & clinical findings & clinical decisions \\
\midrule
most frequent answer & 40.0{\tiny\,(36.8, 43.0)} & 58.7{\tiny\,(54.9, 62.4)} \\
clinician$^\ddagger$ & 44.4{\tiny\,(34.8, 57.4)} & 14.0{\tiny\,(7.1, 23.7)} \\
\midrule
\multicolumn{3}{@{}l}{\textit{general-purpose closed-source models}} \\
\quad GPT-5.5{\tiny\citep{openai2026gpt55}} & 63.6{\tiny\,(59.0, 68.5)} & 27.7{\tiny\,(22.6, 33.3)} \\
\addlinespace
\multicolumn{3}{@{}l}{\textit{general-purpose open-weight models}} \\
\quad Qwen3.8-27B{\tiny\citep{qwen2026qwen38checkpoint}} & 62.7{\tiny\,(58.4, 67.2)} & 25.6{\tiny\,(20.1, 31.9)} \\
\quad Gemma-4-31B{\tiny\citep{gemmateam2026gemma4}} & 63.5{\tiny\,(58.9, 68.4)} & 23.4{\tiny\,(18.7, 28.5)} \\
\quad InternVL3.5-8B-Flash{\tiny\citep{wang2025internvl35}} & 55.3{\tiny\,(51.6, 59.0)} & 33.9{\tiny\,(30.0, 38.3)} \\
\quad Gemma-3-27B{\tiny\citep{gemmateam2025gemma3}} & 53.2{\tiny\,(49.1, 57.4)} & 17.0{\tiny\,(13.7, 20.5)} \\
\ocbshaderow\quad AlphaCura-Qwen-27B & \textbf{74.2}$^*${\tiny\,(69.9, 78.5)} & 64.8$^*${\tiny\,(60.4, 69.1)} \\
\ocbshaderow\quad AlphaCura-31B & 69.8{\tiny\,(64.8, 74.5)} & 64.4$^*${\tiny\,(60.2, 68.6)} \\
\ocbshaderow\quad AlphaCura-8B & 63.3$^*${\tiny\,(59.7, 66.8)} & 59.4$^*${\tiny\,(55.4, 63.2)} \\
\ocbshaderow\quad AlphaCura-Gemma-27B & 70.2$^*${\tiny\,(66.1, 74.2)} & 63.5$^*${\tiny\,(59.4, 67.5)} \\
\addlinespace
\multicolumn{3}{@{}l}{\textit{medical open-weight models}} \\
\quad HuatuoGPT-3-27B{\tiny\citep{chen2026huatuogpt3,freedom2026huatuogpt3}} & 72.4{\tiny\,(68.0, 76.8)} & 35.2{\tiny\,(31.1, 39.5)} \\
\quad HealthGPT-Pro-27B{\tiny\citep{lin2025healthgpt,lintw2026healthgptpro}} & 57.9{\tiny\,(54.1, 61.8)} & 41.9{\tiny\,(37.2, 46.6)} \\
\quad MedGemma-27B{\tiny\citep{sellergren2025medgemma}} & 54.0{\tiny\,(50.1, 58.0)} & 24.5{\tiny\,(20.3, 29.1)} \\
\quad Lingshu-I-8B{\tiny\citep{lasateam2025lingshu,lingshu2026lingshui8b}} & 55.3{\tiny\,(51.9, 58.7)} & 21.6{\tiny\,(18.1, 24.9)} \\
\quad MedGemma-1.5-4B{\tiny\citep{sellergren2026medgemma}} & 48.1{\tiny\,(44.6, 51.6)} & 16.6{\tiny\,(13.2, 20.3)} \\
\ocbshaderow\quad AlphaCura-Huatuo-27B & 74.1{\tiny\,(69.7, 78.3)} & 55.4$^*${\tiny\,(49.9, 60.7)} \\
\ocbshaderow\quad AlphaCura-HealthGPT-27B & 73.0$^*${\tiny\,(68.8, 77.2)} & \textbf{64.9}$^*${\tiny\,(60.7, 69.4)} \\
\ocbshaderow\quad AlphaCura-MedGemma-27B & 68.3$^*${\tiny\,(63.5, 72.9)} & 60.9$^*${\tiny\,(56.6, 65.1)} \\
\ocbshaderow\quad AlphaCura-Lingshu-8B & 64.5$^*${\tiny\,(60.2, 68.8)} & 58.5$^*${\tiny\,(54.5, 62.4)} \\
\ocbshaderow\quad AlphaCura-4B & 62.9$^*${\tiny\,(58.1, 67.6)} & 59.6$^*${\tiny\,(55.3, 63.9)} \\
\bottomrule
\end{tabular*}
\begin{tablenotes}[flushleft]
\scriptsize
\item[$\ddagger$] An independent clinician answered 129 questions from 18 test patients.
\end{tablenotes}
\end{threeparttable}
\end{table}

\subsection{Benchmark Overview: Findings, Decisions, Overall Accuracy, and Additional Metrics}
\label{sec:supp_group_results}
Complementing Table~1 and Figures~1 and~3 of the main paper, \cref{tab:supp_group_cis} reports accuracy and 95\% CIs on \emph{clinical findings} ($n=926$) and \emph{clinical decisions} ($n=542$) across the baseline, clinician reader, all ten zero-shot models, and all nine AlphaCura models, and the open-loop points of \cref{fig:supp_input_changes} show overall accuracy ($n=1,468$), \emph{single-choice balanced accuracy} ($n=1,123$, 116 observed classes), and \emph{multi-select F1} ($n=345$, 101 observed options) of the zero-shot models. The patient-blind most-frequent-answer baseline reaches 58.7\% on clinical-decision accuracy by predicting frequent outcomes such as ``None of the above,'' but drops to 16.4\% on single-choice balanced accuracy and 4.9\% on multi-select F1. Every zero-shot model significantly exceeds the baseline on clinical findings (48.1\%--72.4\% vs.\ 40.0\%), single-choice balanced accuracy (39.2\%--61.3\% vs.\ 16.4\%), and multi-select F1 (8.1\%--28.0\% vs.\ 4.9\%), yet falls significantly below it on clinical decisions (16.6\%--41.9\%), where all nine AlphaCura models significantly exceed every zero-shot model. Fine-tuning on AlphaCura-DB raises AlphaCura-4B and AlphaCura-8B to 59.6\% and 59.4\% on clinical decisions and 61.6\% and 61.9\% overall accuracy while significantly improving single-choice balanced accuracy ($41.3\%\rightarrow 45.1\%$ and $48.6\%\rightarrow 51.8\%$) and raising multi-select F1 ($9.1\%\rightarrow 10.7\%$ and $13.9\%\rightarrow 20.4\%$) over their paired tiled-image baselines, with 27B--31B AlphaCura models reaching up to 63.9\% balanced accuracy and 36.5\% multi-select F1 (\cref{fig:supp_alphacura_performance}).

Splitting the 542 clinical-decision test questions by ground-truth type explains the gap to the 58.7\% baseline (Section~6.2 of the main paper). On the 221 clinical-decision questions whose ground truth is ``None of the above'' (such as when no treatment modification is made or no additional diagnostic test is ordered at that decision point), the baseline reaches 91.0\%, whereas zero-shot models score between 6.3\% (Gemma-3-27B) and 66.5\% (HealthGPT-Pro-27B) because they over-select active interventions. On the remaining 321 clinical-decision questions whose ground truth is a listed clinical option, the baseline scores 36.4\% and zero-shot models range from 16.8\% (Gemma-4-31B) to 33.3\% (HuatuoGPT-3-27B), below the 36.4\% baseline and within the 8\% ground-truth review bound.

\subsection{Per-Question-Type Results Across All Ten Zero-Shot Models}
\label{sec:supp_secondary}
\Cref{fig:supp_question_type_results} compares exact-match accuracy with single-choice balanced accuracy and multi-select F1 across the 23 question types with both metrics available for all ten zero-shot models (including GPT-5.5). Models achieve high accuracy and balanced recall on cancer presence, primary tumor site, histologic type, and follow-up tumor change, but drop sharply on T, N, and stage-group staging, standalone scan tumor-site identification, anticancer drug selection, ordered diagnostic tests, and supportive care. Cohort-level single-choice balanced accuracy and multi-select F1 appear in \cref{fig:supp_input_changes}, and omitted- versus additional-option multi-select error rates appear in \cref{sec:supp_error_breakdowns}.

\subsection{Paired Source-Modality Ablations}
\label{sec:supp_modalities}
\begin{figure*}[t]
\centering
\includegraphics[width=\textwidth]{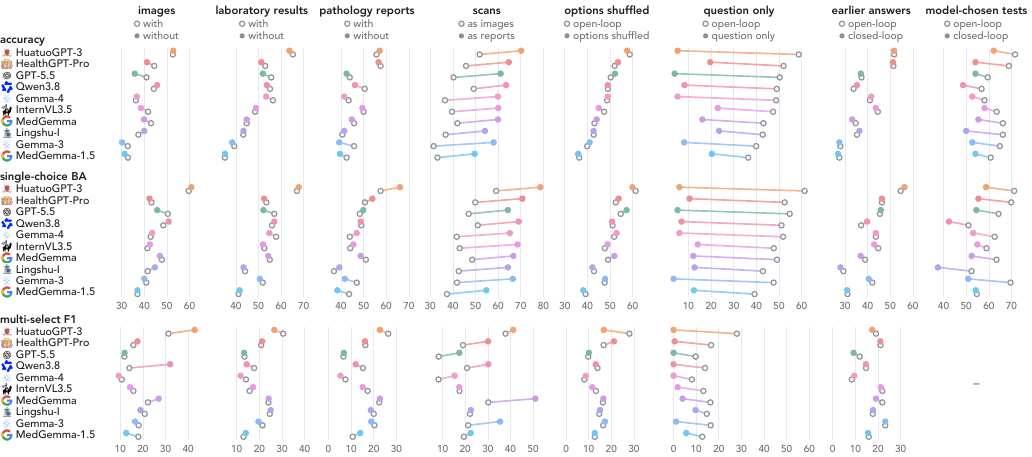}
\caption{\textbf{Removing the images changes accuracy by at most 5.2 points, whereas replacing images with imaging reports raises accuracy by 14.3 to 26.5 points and removing the patient record drops accuracy by 16.1 to 53.5 points.} Hollow and filled points compare the two settings named above each column across the ten zero-shot models, and lines connect them. Panels show accuracy, single-choice balanced accuracy (BA), and multi-select F1 (\%); they share one scale and span only the range of their values, so line length gives the size of a change. Across 30 paired modality removals (10 models $\times$ 3 modalities; $n=597$, 534, and 212), 24 of 30 95\% CIs include zero (\cref{sec:supp_modalities}); the fourth column compares scans given as images versus imaging reports ($n=419$; \cref{sec:supp_reports}). Without the patient record, accuracy drops below 24\% across all models, and shuffling option order changes accuracy by at most 2.5 points ($n=1{,}468$; \cref{sec:supp_controls}). Closed-loop earlier answers shift downstream accuracy by at most 1.4 points ($n=346$), whereas restricting closed-loop records to model-chosen tests reduces diagnosis and staging accuracy by 5.4 to 16.2 points across all models ($n=74$; \cref{sec:supp_sequential}). A dash marks a column with no multi-select questions, and logos identify the models or their affiliations.}
\label{fig:supp_input_changes}
\end{figure*}

To test whether zero-shot vision-language models use images, recent laboratory results, or linked pathology reports (Section~6.5 and Table~3 of the main paper), \cref{fig:supp_input_changes} shows accuracy with and without each modality, single-choice balanced accuracy, and multi-select F1 on the same questions. Across 30 paired removals (10 models $\times$ 3 modalities), 24 of 30 95\% CIs include zero: removing images changes accuracy across the 597 questions by at most $5.2$ points (significant for only four of ten models), and removing recent laboratory results or linked pathology reports leaves most models unchanged because later record entries summarize earlier pathology reports and laboratory results.

\subsection{Closed-Loop Evaluations: Earlier Answers and Next-Test Ordering}
\label{sec:supp_sequential}
\begin{figure*}[t]
\centering
\includegraphics[width=\textwidth]{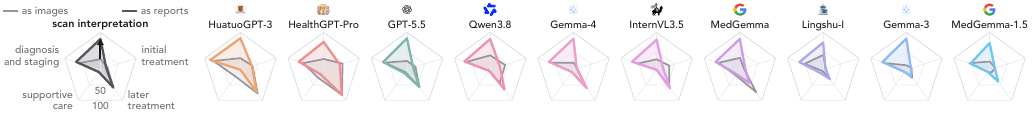}
\caption{\textbf{Replacing images with imaging reports raises scan-interpretation accuracy by 33.3 to 71.2 points across all models but does not improve clinical decisions (\textminus{}8.1 to +7.3 points on 123 questions).} Each radar splits the column \emph{scans} of \cref{fig:supp_input_changes} by task: scans given as images (gray) versus imaging reports (color) on the paired questions of \cref{sec:supp_reports}. Spokes run from 0\% accuracy at the center to 100\% at the outer ring, for the five tasks with at least 10 questions: scan interpretation ($n=132$), initial treatment ($n=62$), later treatment ($n=23$), supportive care ($n=27$), and diagnosis and staging ($n=162$). The first radar names the spokes and shows the median of the ten models; its arrow marks the gain on scan interpretation, whose ground truth derives from those reports. Follow-up imaging ($n=2$), next tests ($n=4$), and treatment intent ($n=7$) are not shown. Logos identify the models or their affiliations.}
\label{fig:supp_reports_by_task}
\end{figure*}

Sequential clinical evaluation can couple upstream and downstream decisions at two distinct levels: propagating a model's earlier answers while keeping clinician-chosen test results fixed, or changing what clinical evidence enters the patient's subsequent record after an upstream decision. Prior multi-stage oncology benchmarks either reset each decision point to the clinician-recorded record (\emph{open-loop})~\citep{zhang2026patient,li2026opentumorboard} or carry earlier model predictions forward over fixed clinician-chosen test results~\citep{hao2026lungcure,vasilev2025mtbbench}, whereas clinical-agent benchmarks that restrict test results to model-chosen tests evaluate single encounters without longitudinal 3D scans or cancer treatment decisions~\citep{hager2024evaluation,nori2026sequential,schmidgall2026agentclinic}. Section~6.6 and Figure~5 of the main paper therefore pair both closed-loop evaluations on AlphaCura-DB (\cref{fig:supp_input_changes}):
\begin{enumerate}
    \item \textbf{Closed-loop earlier answers with the patient record unchanged ($n=346$ downstream questions across 76 test patients):} Replacing stated ground-truth earlier answers with each model's own predictions while keeping the record entries and images of clinician-chosen tests intact shifts downstream accuracy by at most $1.4$ percentage points (all ten 95\% CIs include zero), and $2\times2$ factorial tests combining earlier-answer replacement with image, recent-laboratory, or linked-pathology removal show no statistically significant interaction across HealthGPT-Pro-27B, Gemma-4-31B, and GPT-5.5 ($-2.9$ to $+1.4$ points; all nine 95\% CIs include zero). Retaining clinician-chosen test results thus buffers upstream answer errors.
    \item \textbf{Closed-loop test ordering with model-chosen next tests ($n=74$ downstream questions on diagnosis and staging across 12 test patients):} Counterfactual treatment rollouts require simulated patient physiology~\citep{li2024agenthospital}, whereas diagnostic test ordering permits exact gating on real hospital records because diagnostic tests reveal pre-existing disease state before treatment. Sharing the identical record and images prior to the next-tests question, the open-loop input appends the results and images of clinician-chosen tests while the closed-loop input retains only those of model-chosen tests (returning an unavailable-result note for unrecorded tests and hiding unrequested results). Because 287 of 290 zero-shot answers on next tests are errors, downstream diagnosis and staging accuracy drops across all ten models by $5.4$ to $16.2$ points (statistically significant for Gemma-3-27B, HealthGPT-Pro-27B, and Lingshu-I-8B), accompanied by consistent drops in single-choice balanced accuracy. Sequential degradation therefore stems from missing upstream diagnostic evidence rather than propagating earlier answers.
\end{enumerate}

\subsection{Answer-Option and Record Shortcut Controls}
\label{sec:supp_controls}
Section~6.4 and Table~2 of the main paper evaluate sensitivity to option-position biases and question-text priors without reading the patient record. \Cref{fig:supp_input_changes} shows accuracy, single-choice balanced accuracy, and multi-select F1 across all 1,468 test questions for both shortcut controls: (i) \emph{options shuffled}, which permutes all non-ordered options while preserving the patient record, and (ii) \emph{question only}, which provides only the questions and option lists without any patient record or images. Removing the patient record significantly drops accuracy by $16.1$ to $53.5$ percentage points across all ten models, reducing single-choice balanced accuracy to $3.4\%\text{--}14.1\%$ and multi-select F1 to $0.0\%\text{--}9.7\%$ ($0.0\%$ for four models), whereas shuffling option order changes accuracy by at most $2.5$ percentage points and leaves every model within its open-loop 95\% CI. Conversely, on the 76 test questions where prior clinical evidence is insufficient and the ground truth is ``Cannot be determined from the information given'' (Section~6.2 of the main paper), the most-frequent-answer baseline scores 0.0\%, whereas zero-shot models reading the incomplete record reach 22.4\%--85.5\%.

\subsection{Replacing Images with Imaging Reports}
\label{sec:supp_reports}
Following Section~6.5 and Table~3 of the main paper, we evaluate the 419 paired test questions under two paired inputs: \emph{as images} (images of prior scans with their paired imaging reports hidden) versus \emph{as reports} (images removed and their paired full-text imaging reports restored). \Cref{fig:supp_input_changes} shows overall accuracy under both inputs, single-choice balanced accuracy, and multi-select F1 in its column \emph{scans}, and \cref{fig:supp_reports_by_task} shows accuracy by task.

Replacing images with expert imaging reports significantly raises overall accuracy by $+14.3$ to $+26.5$ percentage points across all ten zero-shot models (\cref{fig:supp_input_changes}). By task (\cref{fig:supp_reports_by_task}), gains concentrate on \emph{clinical findings} ($+20.3$ to $+38.2$ points across the nine open-weight models on 296 questions), specifically on the 132 standalone scan-interpretation questions ($+33.3$ to $+71.2$ points, rising from 12.1\%--39.4\% with images to 71.2\%--84.1\% with reports, which are the ground-truth source for that task) alongside modest gains on diagnosis and staging ($-3.1$ to $+15.4$ points on 162 questions). By contrast, across all 287 questions outside scan interpretation ($+1.0$ to $+10.1$ points) and on the 123 questions evaluating \emph{clinical decisions} ($-8.1$ to $+7.3$ points), even expert imaging reports do not raise zero-shot accuracy on treatment decisions.

\section{Error Analysis}
\label{sec:supp_failures}

This section defines the seven mutually exclusive error categories and provides model-, task-, and question-type breakdowns supporting Figure~4 and Section~6.3 of the main paper.

\begin{figure*}[t]
\centering
\includegraphics[width=\textwidth]{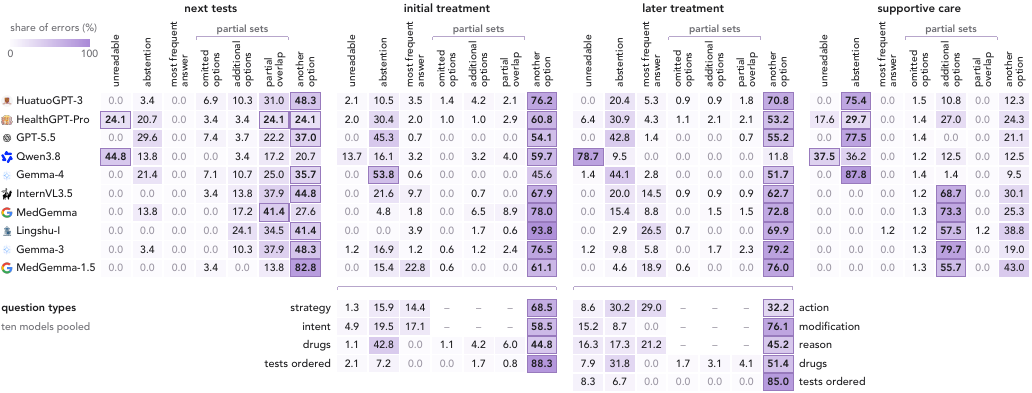}
\caption{\textbf{Within supportive care, GPT-5.5, Gemma-4-31B, and HuatuoGPT-3-27B err mainly by abstention (75.4\%--87.8\%), whereas five open-weight models add extra options (55.7\%--79.7\%).} Top: each panel splits one task row of Figure~4 of the main paper by model, and cells show the share (\%) of each model's errors (29, 198, 206, and 86 questions per model). On initial and later treatment, nine of the ten models most often select another option; Gemma-4-31B abstains most on initial treatment (53.8\%), and Qwen3.8-27B gives unreadable outputs on later treatment (78.7\%). Bottom: the same two tasks by question type, pooled over the ten models (41 to 529 errors per row); abstention concentrates on drug selection (42.8\% and 31.8\%), whereas strategy (68.5\%), modification (76.1\%), and tests ordered (88.3\% and 85.0\%) mostly select another option. Rows sum to 100\% before rounding. Treatment intent is not shown: nine of the ten models make fewer than 10 errors on its 23 questions (Figure~4 pools its 35 errors). Outlines mark the most frequent category of each row, and a dash marks a partial-set category, which cannot occur on single-choice question types.}
\label{fig:supp_errors_by_task}
\end{figure*}

\begin{figure}[t]
\centering
\includegraphics[width=\columnwidth]{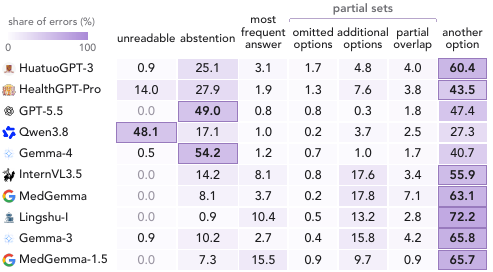}
\caption{\textbf{GPT-5.5 and Gemma-4-31B abstain in 49.0\% and 54.2\% of their errors on clinical decisions, whereas seven of the eight other models most often select another option (43.5\%--72.2\%).} Cells show the share (\%) of each zero-shot model's errors on the 542 test questions on clinical decisions, pooled over all five tasks (row denominators: 315 to 452 errors; rows sum to 100\% before rounding). Qwen3.8-27B errs most often with unreadable outputs (48.1\%), and MedGemma-1.5-4B and Lingshu-I-8B select the most frequent answer in 15.5\% and 10.4\% of their errors. Outlines mark the most frequent category per model, and darker purple marks a larger share, as in Figure~4 of the main paper.}
\label{fig:supp_errors_by_model}
\end{figure}

\subsection{Error Categories}
\label{sec:supp_error_categories}
Every error across the 542 clinical-decision test questions (3,970 total errors across the ten zero-shot models) is assigned to one of seven mutually exclusive categories in precedence order:
\begin{enumerate}
    \item \textbf{Unreadable:} Output is empty or cannot be parsed into valid option indices.
    \item \textbf{Abstention:} Selecting ``None of the above'' or ``Cannot be determined from the information given'' when the ground truth is one or more listed clinical options.
    \item \textbf{Most frequent answer:} Predicting the training-set most frequent answer of that question type when the patient's ground truth differs.
    \item \textbf{Omitted options:} On multi-select questions, predicting a non-empty strict subset of the ground-truth options.
    \item \textbf{Additional options:} On multi-select questions, predicting a strict superset that includes every ground-truth option plus extra options.
    \item \textbf{Partial overlap:} On multi-select questions, predicting an overlapping option set that both omits at least one ground-truth option and adds at least one extra option.
    \item \textbf{Another option:} Selecting a disjoint listed option or option set.
\end{enumerate}
Following Figure~4 of the main paper, an error denotes a difference from the ground truth rather than a judgment of clinical acceptability.

\subsection{Breakdowns by Model, Task, and Question Type}
\label{sec:supp_error_breakdowns}
Figure~4 of the main paper pools all 3,970 zero-shot clinical-decision errors into one row per task. \Cref{fig:supp_errors_by_task,fig:supp_errors_by_model} break those errors down by model within each task (\cref{fig:supp_errors_by_task}, top), by question type within multi-question treatment tasks (\cref{fig:supp_errors_by_task}, bottom), and by model across all 542 clinical-decision test questions (\cref{fig:supp_errors_by_model}). Category shares sum to 100\% of each row's errors before rounding, and partial-set categories apply only to multi-select questions.

\nbf{Errors by task and model (\cref{fig:supp_errors_by_task}, top)}
Error distributions differ across tasks:
\begin{itemize}[leftmargin=*,nosep,itemsep=1.5pt]
    \item \textbf{Next tests:} Zero-shot models miss 287 of 290 evaluations, dividing errors between partial-set overlaps (\emph{omitted}, \emph{additional}, and \emph{partial overlap}) and disjoint \emph{another option} selections.
    \item \textbf{Initial and later treatment:} Gemma-4-31B and GPT-5.5 abstain in 42.8\%--53.8\% of errors, whereas open-weight models most often select \emph{another option} or the \emph{most frequent answer} (with Qwen3.8-27B producing 78.7\% unreadable outputs on later treatment).
    \item \textbf{Supportive care:} Gemma-4-31B, GPT-5.5, and HuatuoGPT-3-27B err mainly by abstaining (75.4\%--87.8\%), whereas five open-weight models include every ground-truth supportive measure alongside extra measures (\emph{additional options}, 55.7\%--79.7\%).
\end{itemize}

\nbf{Errors by question type (\cref{fig:supp_errors_by_task}, bottom)}
\emph{Initial treatment} (four question types) and \emph{later treatment} (five question types) group distinct clinical choices. Pooling all ten zero-shot models within each question type shows that \emph{abstention} concentrates on multi-select anticancer \emph{drugs} (42.8\% and 31.8\% of errors) and later-treatment \emph{action} (30.2\%); \emph{most frequent answer} errors concentrate on later-treatment \emph{action} (29.0\%) and \emph{reason} (21.2\%); and single-choice \emph{strategy} (68.5\%), \emph{modification} (76.1\%), and multi-select \emph{tests ordered} (88.3\% and 85.0\%) err mainly by selecting \emph{another option}.

\nbf{Errors by model (\cref{fig:supp_errors_by_model})}
Across all 542 clinical-decision questions per model, GPT-5.5 and Gemma-4-31B abstain in 49.0\% and 54.2\% of errors, Qwen3.8-27B produces unreadable outputs in 48.1\%, and the remaining seven open-weight models most often select \emph{another option} (43.5\%--72.2\%), followed by \emph{additional options} on multi-select questions and the \emph{most frequent answer} on MedGemma-1.5-4B (15.5\%) and Lingshu-I-8B (10.4\%).

\section{Limitations}
\label{sec:supp_limitations}

AlphaCura-DB is constructed from de-identified longitudinal records at a single cancer center translated from Russian into English, so recorded decisions reflect one institution's clinical practice and formulary. Ground truth captures what treating clinicians recorded in the patient record under closed-schema extraction, quote verification, and clinician review (\cref{sec:supp_curation}). Multimodal inputs provide up to 85 sampled $448\times448$ 2D images (or $4\times4$ tiled images) per decision point rather than full 3D volumes, and zero-shot evaluation covers nine open-weight models up to 31B parameters plus GPT-5.5. The closed-loop test-ordering evaluation (74 questions across 12 test patients; \cref{sec:supp_sequential}) and the clinician reader study (129 questions across 18 test patients; \cref{sec:supp_reader}) cover subsets of the test split. AlphaCura-DB is retrospective and makes no claim regarding prospective patient outcomes or autonomous care, and AlphaCura models are research artifacts not intended for clinical use.

\end{document}